\documentclass[11pt]{article}

\usepackage[final]{acl}

\usepackage{times}
\usepackage{latexsym}

\usepackage[T1]{fontenc}

\usepackage[utf8]{inputenc}

\usepackage{microtype}

\usepackage{inconsolata}

\usepackage{graphicx}
\usepackage{tikz}

\usepackage{booktabs}
\usepackage{amsmath,amssymb}
\newcommand{\CarryKVCodeURL}{https://github.com/Yoon-Jeong-ho/CarryKV}
\newcommand{\CarryKVDataURL}{https://huggingface.co/datasets/yoonLM/CarryKV}
\hypersetup{pdftitle={Same Text, Different Bindings: Relational Memory in Contextualized KV States},
            pdfauthor={Jeongho Yoon and Heuiseok Lim}}
\title{Same Text, Different Bindings: \\ Relational Memory in Contextualized KV States}

\author{
\textbf{Jeongho Yoon}, Heuiseok Lim\thanks{Corresponding author.}\\
Department of Computer Science and Engineering, Korea University\\
\texttt{\{aa007878,limhseok\}@korea.ac.kr}
}

\begin{document}
\maketitle
\begingroup
\renewcommand{\thefootnote}{}
\footnotetext{Our code is on \href{\CarryKVCodeURL}{GitHub} and our data on
\href{\CarryKVDataURL}{Hugging Face}.}
\endgroup

\begin{abstract}
Two conversations can yield the same summary even
when they assign a project to different teams.
Can a language model still tell which team is responsible
once the original conversation is gone?
We show that the key--value (KV) states of summary tokens
can preserve relationships that the text leaves unstated.
We introduce CarryKV, a training-free method that retains
the states computed in the original context and repositions
their keys for reuse in a new context.
We evaluate CarryKV using controlled entity and value
lists and NatRel, a collection of 120 pairs of synthetic
conversations spanning eight everyday relations.
Within each pair, we swap the values assigned to two
entities while keeping the memory and question tokens
identical. We measure \emph{dual recovery}, the fraction
of swapped entities for which the model answers correctly
in both histories.
On NatRel, we compare CarryKV with head-wise SnapKV
across 13 models at equal KV budgets.
When the question is unknown at cache construction,
CarryKV achieves higher dual recovery on all 13 models,
averaging 80.3\% versus 39.9\% for SnapKV using the full
memory to select source tokens.
When the question is known, both methods exceed 92\%
mean dual recovery on that question. Reusing the same
caches for other questions yields 81.4\% for CarryKV
and 19.2\% for SnapKV.
\end{abstract}

\section{Introduction}
\label{sec:introduction}

Large language models (LLMs) increasingly rely on
memory systems to retain information from documents
and interactions beyond their active context windows.
Systems such as MemGPT and Generative Agents preserve
and reuse past experiences
\citep{packer2023memgpt,park2023generative},
while LoCoMo and LongMemEval highlight persistent
challenges in recalling and reasoning over long-term
interactions
\citep{maharana2024locomo,wu2025longmemeval}.
Existing approaches compress earlier contexts into
shorter text or learned latent representations
\citep{jiang2023llmlingua,pan2024llmlingua2,
mu2023gist,chevalier2023autocompressor,ge2024icae}.
Yet even a textual memory acquires history-conditioned
key--value (KV) states while attending to its source
context. Reconstructing these states from the surviving
text alone discards the original contextualization
\citep{kontonis2026memento,li2026notes}.

\begin{figure}[t]
    \centering
    \includegraphics[width=\columnwidth]{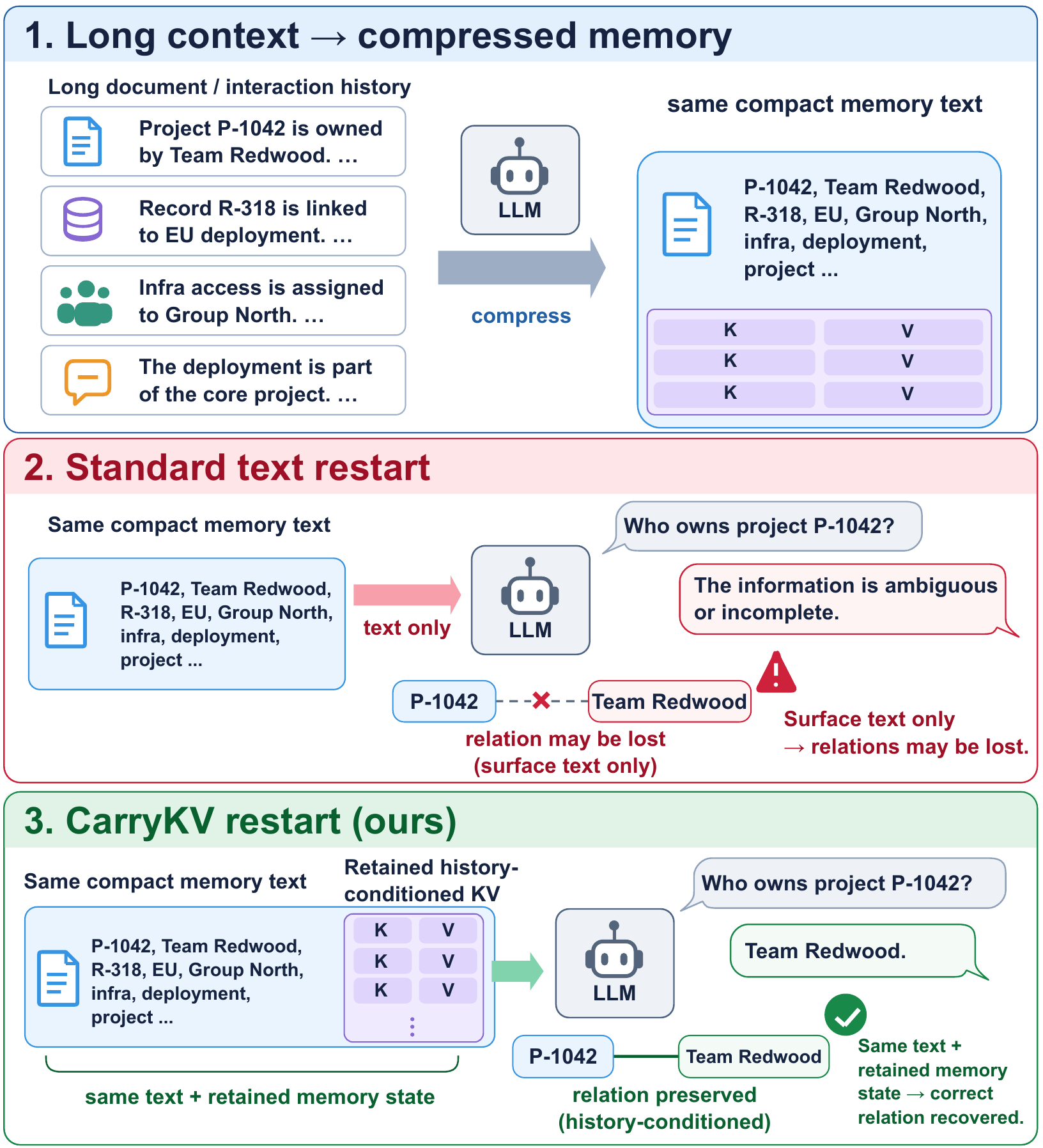}
    \caption{
        \textbf{Textual memory versus contextualized memory.}
        A compact memory retains entities and values
        without explicitly specifying their relations.
        Fresh Text recomputes memory KV without the
        source history, whereas CarryKV preserves its
        history-conditioned states for subsequent generation.
        Responses are illustrative.
    }
    \label{fig:memory-concept}
\end{figure}

Consider the memory in Figure~\ref{fig:memory-concept}.
It lists project P-1042 and Team Redwood but leaves their
relationship unstated. Exchanging the owners of two projects
would leave this list unchanged. Would a model still name
Team Redwood as the owner of P-1042, and would its answer
change if the other team had owned the project?

MEMENTO and \emph{Models Take Notes at Prefill} show that
contextualized KV states can retain information beyond
the visible text \citep{kontonis2026memento,li2026notes}.
Work on entity--attribute binding identifies mechanisms that
route a query to a particular value
\citep{feng2024binding,gurarieh2026mixing,wu2026routing_record}.
We test whether the KV states of \emph{identical memory tokens}
can preserve \emph{different bindings} across histories.
We swap the values assigned to two entities and ask
the same question after source eviction. For \emph{dual
recovery}, the frozen model must change its answer to
match the assignment in each history.

We introduce \textbf{CarryKV} (\emph{Contextualized KV Retention
and Restart}). CarryKV retains only the KV states of the
shared memory tokens and relocates their keys for a fresh
restart. Fresh Text recomputes the states from the same
tokens without the source history (Figure~\ref{fig:protocol}).

Can a cache built to answer who owns P-1042 also tell
us who owns another project? We test this on NatRel,
a set of paired synthetic conversations. CarryKV and
query-aware SnapKV both exceed 92\% mean dual recovery
on the question used to build the cache. We then reuse
each cache for the remaining questions.

We make three contributions.
\begin{itemize}
\item We isolate \textbf{history-specific binding recovery}
with a matched-text counterfactual and extend it from
controlled inventories to conversations about eight
everyday relations. We evaluate 14 models on the
same 120 conversation pairs.
\item We identify \textbf{KV heads that influence binding
retrieval} and distinguish causal redirection in a
contextualized cache from recovery in a fresh cache.
\item When we \textbf{reuse a cache across questions}, CarryKV
outperforms query-aware SnapKV on all 13 models in
the NatRel comparison. At equal KV budgets, the mean gain in dual
recovery is 62.2 percentage points. We also test recovery when
generated summaries mention a value but omit its binding.
\end{itemize}

\section{Related Work}
\label{sec:related}

\subsection{Context Compression and Memory Representations}

Long-context processing has motivated approaches that preserve earlier information through compact text, learned representations, or selected KV states. Text-based methods such as LLMLingua and LLMLingua-2 reduce prompt length by retaining informative tokens \citep{jiang2023llmlingua,pan2024llmlingua2}. Learned memory methods instead encode context into reusable internal representations: Gist Tokens compress prompts into specialized token states, AutoCompressors accumulate recurrent soft summaries, and ICAE learns compressed memory slots \citep{mu2023gist,chevalier2023autocompressor,ge2024icae}.
Prior work also uses continuous representations to condition
generation on text or multimodal inputs and to refer to individual
input words by position \citep{yoon2026towards,yoon2026learning,yoon2026multimodal}.

KV-cache methods address memory constraints by retaining or reconstructing internal states. StreamingLLM preserves attention sinks and recent tokens, while H2O and SnapKV select influential cache positions using attention-based criteria \citep{xiao2024streamingllm,zhang2023h2o,li2024snapkv}. More recent approaches, including RestoreKV and IndexMem, complement eviction with learned restoration or auxiliary latent memory \citep{baek2026restorekv,yang2026indexmem}.

At a fixed KV budget, do bindings survive more reliably
in the states of selected source tokens or in those of
memory tokens that attended to the source? We vary
which question, if any, is known at capture time.

\subsection{Contextualized KV Memory and Reuse}

KV states encode information from the context available during their computation, making them a natural substrate for persistent memory. LongMem stores historical KV representations and retrieves them through a trained memory-reading network \citep{wang2023longmem}. Related systems investigate reuse across changing contexts: CacheBlend combines precomputed caches through selective recomputation, KV Packet enables context-independent reuse with trainable adapters, and KVShareArena evaluates reuse across contexts and model versions \citep{yao2025cacheblend,chen2026kvpacket,shi2026kvsharearena}. These studies establish the importance of contextualization for preserving and reusing cached computation.

More directly, MEMENTO trains models to compress intermediate reasoning into compact mementos and demonstrates that their contextualized KV states carry information beyond the visible summaries. Its same-text restart experiment shows that recomputing memento KV after removing preceding reasoning blocks reduces downstream accuracy \citep{kontonis2026memento}. Models Take Notes at Prefill further shows that downstream KV states can retain conclusions formed during prefill, supporting causal editing and positional composition of cached representations \citep{li2026notes}.

\begin{figure*}[t]
    \centering
    \includegraphics[width=\textwidth]{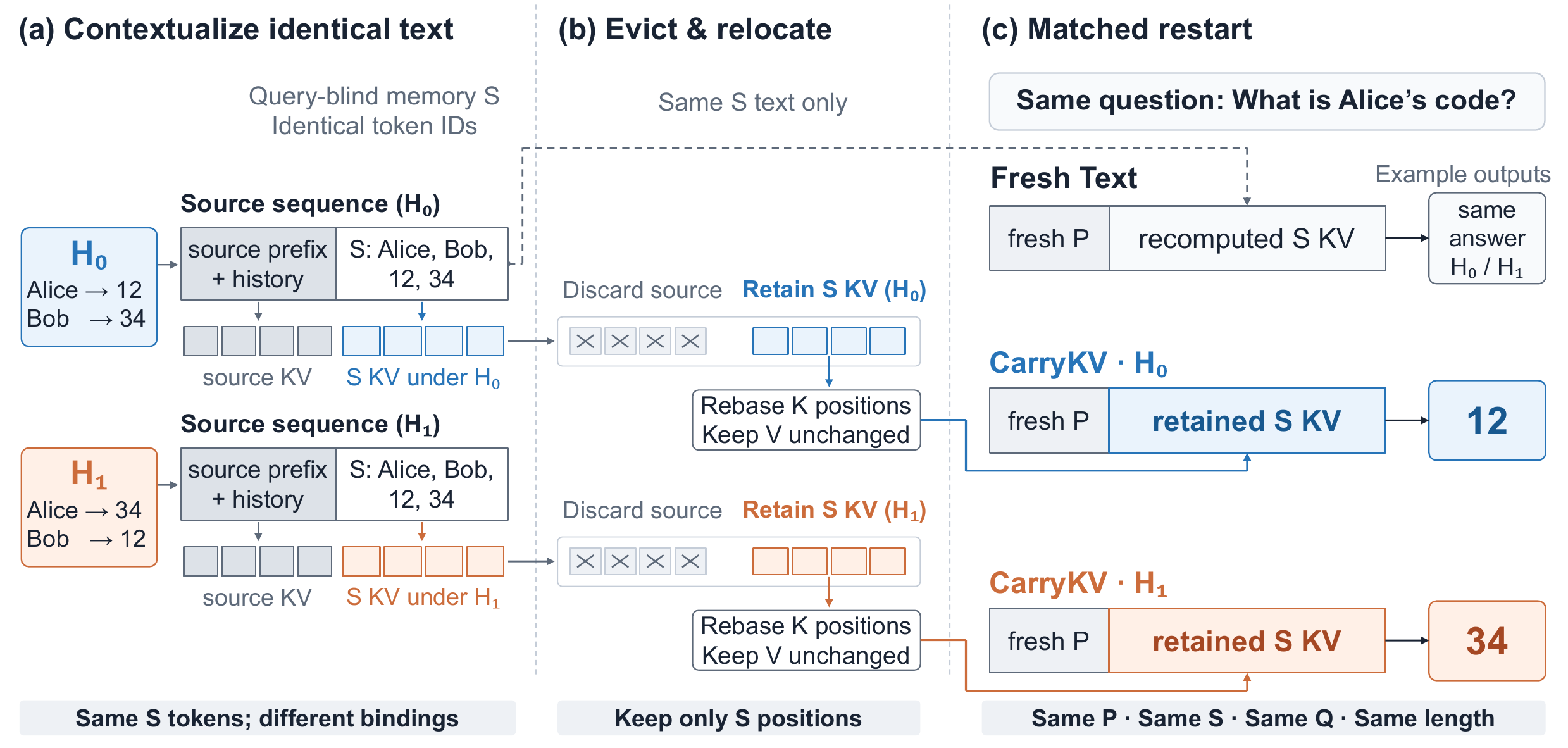}
    \caption{
        \textbf{CarryKV and the matched-text restart.}
        (a) Identical memory tokens acquire different KV states under counterfactual histories.
        (b) Source-side KV is discarded, while memory KV is retained and positionally rebased.
        (c) Fresh Text recomputes memory KV, whereas CarryKV preserves its history-conditioned state, enabling different answers from identical visible memory.
        Outputs are illustrative.
    }
    \label{fig:protocol}
\end{figure*}

We test whether a model can recover a specific binding
after the source is removed. In Figure~\ref{fig:protocol}, swapping
Alice's and Bob's codes leaves the memory text and
question unchanged but changes the correct answer for
Alice from 12 to 34. We use one cache per history to
check whether the model gives the correct code for
each person under both assignments.

\subsection{Relational Binding and Causal KV Analysis}

Prior mechanistic studies have investigated how language models represent and retrieve entity--attribute relationships.
\citet{feng2024binding} identify binding-ID representations and demonstrate their causal influence on entity--attribute assignments.
\citet{dai2024representation,dai2026cell} characterize ordering-related activation subspaces and subsequently identify cell-based representations of entity--relation--attribute bindings.
\citet{gurarieh2026mixing} further show that relational retrieval combines positional, lexical, and reflexive mechanisms, highlighting the interaction of multiple signals in binding retrieval.

At the KV level, \citet{wu2026routing_record} identify routing records in operation-token states through causal transplantation and demonstrate that a separately trained reader can recover additional relational payload information. This establishes that contextualized KV states can influence relational retrieval and contain information accessible through different readout mechanisms.

We use matched donor--receiver interventions
\citep{zhang2024activation} to test which assignment the frozen
model retrieves from the surviving memory and which KV heads
influence that choice. Transplanting keys between histories
tests whether they can redirect an existing memory. Adding
the same kind of keys to a fresh cache tests whether they
can recover a binding without contextualized values.

\section{CarryKV: Contextualized KV Retention and Restart}
\label{sec:method}

CarryKV retains the KV states that a frozen model computes for
a short memory while its source history is still available.
Figure~\ref{fig:protocol} shows how capture, source eviction,
and positional rebasing prepare that memory for reuse.

\subsection{Contextualized Memory Capture}
\label{sec:capture}

Let $H$ denote a source history and $S=(s_1,\ldots,s_m)$ a textual memory prepared independently of the downstream question $Q$. During capture, the frozen model processes
\begin{equation}
X_H =
P_{\mathrm{head}}
\Vert H
\Vert P_{\mathrm{tail}}
\Vert S,
\label{eq:capture}
\end{equation}
where $P_{\mathrm{head}}$ and $P_{\mathrm{tail}}$ are the capture scaffolds.

Because $S$ is processed after $H$, its KV states can incorporate information from the preceding history. CarryKV extracts only the memory-token states across all transformer layers:
\begin{equation}
C_H = \operatorname{KV}_S(X_H),
\label{eq:contextual-kv}
\end{equation}
where $\operatorname{KV}_S(\cdot)$ selects the positions corresponding to $S$.

Although $C_H$ contains no source-history positions, its states were formed in the presence of $H$. Thus, identical memory tokens can acquire distinct contextualized states under histories with different relational bindings.

\subsection{History Eviction and Positional Rebasing}
\label{sec:restart}

After capture, CarryKV retains $C_H$ and discards all KV states associated with the original history and capture scaffolds. A fresh, history-free scaffold $P$ is then prefilled for restart.

Because the retained states were computed at positions following the original context, their keys must be relocated to the compact positions after $P$.

Let $b_H$ denote the original starting position of $S$ in the tokenized capture sequence. For memory token $s_i$, the source and destination positions are
\begin{equation}
\begin{aligned}
p_i^{\mathrm{src}} &= b_H+i-1,\\
p_i^{\mathrm{dst}} &= |P|+i-1,
\end{aligned}
\end{equation}
where positions are zero-based and $i\in\{1,\ldots,m\}$.

Under rotary position embeddings, CarryKV rebases each retained key as
\begin{equation}
\widehat{K}_{i,H}^{\ell}
=
R(p_i^{\mathrm{dst}})
R(p_i^{\mathrm{src}})^{-1}
K_{i,H}^{\ell},
\label{eq:rope-rebase}
\end{equation}
where $R(p)$ is the model's rotation at position $p$.
CarryKV undoes the rotation at the original position
and applies the rotation at the new one. Values stay
unchanged, $\widehat{V}_{i,H}^{\ell}=V_{i,H}^{\ell}$.

This operation, denoted by $\mathcal{R}$, moves the keys
without recomputing the memory states that encode the
original context.

\subsection{Matched-Text Restart}
\label{sec:text-restart}

CarryKV combines the freshly computed scaffold cache with the relocated memory states:
\begin{equation}
M_{\mathrm{Carry}}(H,S)
=
\operatorname{KV}(P)
\Vert
\mathcal{R}[C_H].
\label{eq:carry}
\end{equation}

In contrast, Fresh Text reconstructs the cache from the same visible memory without the original history:
\begin{equation}
M_{\mathrm{Text}}(S)
=
\operatorname{KV}(P\Vert S).
\label{eq:text}
\end{equation}

Both conditions represent the same restart sequence $P\Vert S$, have identical cache lengths, and continue generation with the same downstream question $Q$. Neither retains the original source-history KV. Their distinction is whether the states of $S$ preserve the original contextualization or are recomputed without it.

For counterfactual histories $H_0$ and $H_1$ sharing identical $S$, Fresh Text produces the same history-independent restart state, whereas CarryKV retains $C_{H_0}$ or $C_{H_1}$. This enables history-specific relational generation to be tested while holding the visible memory and restart inputs fixed.

\paragraph{Query-aware capture.}
The default protocol builds a cache before any question is known.
In the query-aware variant, we insert a capture question $Q_i$
immediately before $H$ in Eq.~\ref{eq:capture}.
We keep $S$ fixed and retain only its KV states.
Starting from a separate copy of the resulting cache for each
$Q_j$ lets us compare the matched case ($i=j$) with reuse
across questions ($i\ne j$). The capture question is absent
from the restart scaffold.

\section{Experimental Setup}
\label{sec:setup}
We first isolate relational recovery using paired histories,
then examine the states that support recovery and the uses
of a single cache across questions and memory formats.

\subsection{Counterfactual Histories and Memory Construction}
\label{sec:setup-data}

We construct paired histories $H_0$ and $H_1$ by exchanging
the values assigned to two entities of the same relation type.
Each pair preserves entity and value membership, frequencies,
fact order, and unaffected relations, while requiring different
correct answers for the swapped entities. A query-blind memory
$S$ is processed after both histories with identical token IDs,
allowing their history-conditioned states to be compared
independently of visible memory content.

In our \emph{Role-Grouped Global Inventories}, each relation
has two independently ordered lists, one of entities and
one of candidate values. For example, swapping the owners
of projects \texttt{park} and \texttt{zone} leaves both the project
list and the list of owners unchanged.
We evaluate 200 pairs with eight facts across two relation
types, roughly 1K tokens per history, and at most 128
memory tokens. We evaluate the same histories and
memories on three frozen models, each with its own
tokenizer.

\paragraph{NatRel.}
We construct 120 counterfactual pairs from free-form
conversations written by Claude Sonnet. Each describes four people
and two of eight everyday relations, such as occupation
and the dish each person will bring to a gathering.
We swap two values of one relation and hold the remaining
text fixed. A shared prose memory lists the people and
candidate values without assigning them to one another.
Each history has four questions, two about swapped facts
and two about unaffected facts.

For example, in one NatRel conversation Noah volunteers to
cook dumplings and Dmitri offers falafel. We exchange the two
dishes in the paired conversation. Both memories list the same
four names and the same dishes. The correct answer to
\emph{Which dish is Noah bringing?} changes from
\emph{dumplings} to \emph{falafel}. A second question about
Dmitri requires the reverse change.

We also vary history length and fact placement and test
model-generated summaries. Appendix~\ref{app:ckv-setup-data}
describes data construction, independent answerability
checks, and which evaluations share source histories.

\subsection{Models and Comparison Conditions}
\label{sec:setup-baselines}

Our controlled comparison uses frozen Qwen3-4B and Qwen3-8B
\citep{yang2025qwen3} and Llama-3.1-8B-Instruct
\citep{grattafiori2024llama3}, abbreviated Llama-3.1-8B.
We use native tokenization and positional encoding, BF16,
eager attention, batch size one, and greedy decoding with
Qwen3 thinking disabled.

On NatRel, we evaluate matched-text recovery across
14 models from six developers (3B--32B parameters).
We compare retention and reuse across the 13 models
for which we ran the same baselines. We evaluate
Qwen3-32B only for matched-text recovery
(Appendix~\ref{app:ckv-models}).

Our primary matched-text comparison uses \emph{CarryKV},
which preserves history-conditioned memory KV states, and
\emph{Fresh Text}, which recomputes memory KV without the
original history (Eqs.~\ref{eq:carry} and~\ref{eq:text}).
Both conditions use identical restart tokens, cache lengths,
and downstream questions within each model. Their distinction
is whether the memory states retain the contextualization
acquired during their original formation.

We also evaluate \emph{Cached Text}, which reuses
history-independent KV, together with \emph{Full Context}
and \emph{Compact Mapping Text}. The latter two provide
information-rich references with access to the original
history or explicitly serialized assignments, respectively.
These conditions distinguish history-conditioned memory
retention from ordinary cache reuse and characterize
relational retrieval under different information
representations.

Implementation details and cache-consistency controls are
provided in Appendix~\ref{app:ckv-setup-implementation}.

\subsection{Causal and Supplementary Evaluations}
\label{sec:setup-interventions}

To examine causal contributions, we transplant KV states
from opposite-binding histories into selected positions
of an already contextualized receiver. We compare joint
K/V, key-only, and value-only interventions, together with
layer-restricted and entity-field controls. The primary
transplantation analyses use 32 history pairs for Qwen3-4B
and 64 pairs for Llama-3.1-8B, with additional controlled
interventions evaluated separately.

A complementary diagnostic replaces selected freshly computed
keys in a Fresh Text cache with their own-history contextualized
counterparts, while keeping all values and unselected keys unchanged.
This separates the ability of selected components to
redirect generation in an already contextualized receiver
from their ability to support relational recovery in a
history-free receiver.

\begin{table*}[t]
    \centering
    \small
    \setlength{\tabcolsep}{4pt}
    \begin{tabular*}{\textwidth}{@{\extracolsep{\fill}}lrrrrrr@{}}
        \toprule
        & \multicolumn{4}{c}{\textbf{Changed-answer accuracy}}
        & \multicolumn{2}{c}{\textbf{CarryKV}} \\
        \cmidrule(lr){2-5}\cmidrule(lr){6-7}
        \textbf{Model} & Fresh Text & CarryKV & Mapping Text & Full Context
        & Dual & Unchanged \\
        \midrule
        Qwen3-4B & 23.0 & \textbf{73.1} & 80.1 & 98.3 & \textbf{54.0} & 66.6 \\
        Qwen3-8B & 20.0 & \textbf{79.4} & 96.4 & 99.9 & \textbf{65.5} & 76.8 \\
        Llama-3.1-8B & 25.6 & \textbf{83.5} & 99.9 & 99.9 & \textbf{72.3} & 80.5 \\
        \bottomrule
    \end{tabular*}
    \caption{Relational recovery (\%) on 200 shared pairs with role-grouped inventories.
    Fresh Text and CarryKV receive identical memory and question tokens.
    Compact Mapping Text gives explicit assignments and Full Context retains the history.
    Each model has 800 changed answers, 400 dual events, and 800 unchanged answers.
    The Llama Full Context reference uses the bare history.}
    \label{tab:strict-global}
\end{table*}

\paragraph{Retention under equal budgets.}
For a memory of $m$ tokens, each method retains $m$ positions
per layer and KV head. CarryKV retains memory positions,
and the selection baselines retain source positions.
The controlled comparison includes Sink + Recent History,
Global-Attention History, and Role-Balanced History.
We adapt H2O \citep{zhang2023h2o} for Qwen3-4B and
SnapKV \citep{li2024snapkv} for the three main models
and Qwen3-14B. We vary the observation window
and whether the question is available at capture
(Appendix~\ref{app:ckv-reuse}).

\paragraph{Generated memories.}
On Qwen3-4B, we evaluate Natural Summary and Source-Aware
Constrained Writer memories generated from the original
history before downstream questions are known.
We compare the two restart methods on each identical
generated memory. We also analyze generated summaries on
NatRel. An independent semantic audit identifies cases in
which the correct value appears in a summary but its link to
the queried entity remains unstated.
Appendix~\ref{app:ckv-setup-protocols} describes the separate
recapture and derived-inventory evaluations.

\subsection{Metrics and Statistical Analysis}
\label{sec:setup-metrics}

Our primary metrics are \emph{changed-answer accuracy}
and \emph{dual recovery}. For $N$ counterfactual history
pairs, changed-answer accuracy measures correctness for
both swapped entities under both histories ($4N$ answers).
Dual recovery requires each swapped entity to be answered
correctly under both histories ($2N$ events), directly
measuring bidirectional recovery of historical assignments.

We additionally report history-specific directionality,
defined as agreement with the corresponding historical
assignment minus agreement with the opposite assignment,
and accuracy on unchanged relations. Causal interventions
are evaluated through donor-binding following and
unchanged-relation preservation. Deterministic Fresh Text has zero dual recovery by
construction because the two histories yield identical
restart inputs but require different answers.
We therefore report changed-answer accuracy and
history-specific directionality alongside dual recovery.

Confidence intervals use 10,000 source-level cluster
bootstrap draws. Paired significance tests and Holm
corrections are applied within predefined test families.
For history-length comparisons, resampling preserves
all renderings of each source pair. Full metric
definitions and statistical procedures appear in
Appendix~\ref{app:ckv-setup-metrics}.

\section{Results}
\label{sec:results}

\subsection{History-Specific Relational Recovery}
\label{sec:results-global}

With memory and question tokens held fixed, CarryKV
raises changed-answer accuracy from 20.0--25.6\% to
73.1--83.5\%, a gain of 50.1--59.4 percentage points
over Fresh Text across the three models
(Table~\ref{tab:strict-global}).

To recover both assignments for project \texttt{zone},
the model must name Gail in one history and Evan
in the other, given the same list of names.
CarryKV answers correctly in \emph{both} histories
for 216/400 swapped entities on
Qwen3-4B, 262/400 on Qwen3-8B, and 289/400 on
Llama-3.1-8B.

On Qwen3-4B, 585 of 800 answers match the current
history and only 75 match the opposite history.
Qwen3-8B and Llama-3.1-8B also favor the current
assignment (Appendix~\ref{app:ckv-role-counts}).
Recovery persists with duplicated values and ungrouped
inventories (Appendices~\ref{app:ckv-controlled}
and~\ref{app:ckv-serialization}). When a writer can record
the assignments reliably, explicit mappings provide
a strong reference.

\paragraph{Longer controlled histories.}
With facts midway through 4K-token histories (64 pairs),
CarryKV achieves 90.6\% changed-answer accuracy on
Qwen3-4B and 96.9\% on Llama-3.1-8B.
We also evaluate two separate Qwen3-4B cohorts. With 16 facts, CarryKV reaches
75.0\% changed-answer accuracy and 65.0\% dual
recovery, compared with 9.8\% and 0\% for Fresh Text.
Holding eight facts fixed and extending the dialogue
from 1K to 8K tokens reduces CarryKV's accuracy
from 69.6\% to 62.9\% and dual recovery from 50.8\%
to 40.0\%. Fresh Text remains at 23.8\% accuracy
(Appendix~\ref{app:ckv-length-placement}).

\subsection{Relational Recovery in Conversations}
\label{sec:results-natrel}

On NatRel, when no question is available at capture,
CarryKV achieves 80.3\% mean dual recovery across
13 models (Table~\ref{tab:natrel-retention}). SnapKV reaches
1.3\% with its standard window, 34.6\% with the last
32 memory tokens, and 39.9\% with the full memory.

\begin{table}[t]
    \centering
    \small
    \setlength{\tabcolsep}{3pt}
    \begin{tabular*}{\columnwidth}{@{\extracolsep{\fill}}lrr@{}}
        \toprule
        \textbf{Method} & \textbf{Changed} & \textbf{Dual} \\
        \midrule
        Fresh Text & 23.0 & 0.0 \\
        Sink + Recent & 1.6 & 0.03 \\
        Global Attention & 41.1 & 31.3 \\
        SnapKV (standard) & 3.4 & 1.3 \\
        SnapKV (last 32) & 44.0 & 34.6 \\
        SnapKV (full memory) & 50.0 & 39.9 \\
        \midrule
        \textbf{CarryKV} & \textbf{87.4} & \textbf{80.3} \\
        \bottomrule
    \end{tabular*}
    \caption{Query-independent recovery on NatRel.
    Changed-answer accuracy and dual recovery are means
    (\%) over 13 models, each evaluated on 120 pairs.
    We retain two decimals for the nonzero rate below 0.1\%.}
    \label{tab:natrel-retention}
\end{table}

\begin{table}[t]
\centering\small
\setlength{\tabcolsep}{2pt}
\begin{tabular*}{\columnwidth}{@{\extracolsep{\fill}}lrrr@{}}
\toprule
& \multicolumn{2}{c}{\textbf{Changed}} & \textbf{Dual} \\
\cmidrule(lr){2-3}\cmidrule(l){4-4}
\textbf{Model} & CarryKV & Full Context & CarryKV \\
\midrule
Qwen2.5-14B & 92.1 & 99.0 & 86.3 \\
Qwen3-14B & 94.0 & 99.2 & 89.2 \\
Qwen3-32B & 96.9 & 99.8 & 94.2 \\
Llama-3.1-8B & 95.2 & 99.8 & 92.1 \\
Gemma-2-9B & 99.0 & 99.8 & 98.3 \\
Gemma-3-12B & 99.4 & 100.0 & 98.8 \\
gpt-oss-20b & 89.8 & 99.2 & 83.8 \\
\bottomrule
\end{tabular*}
\caption{NatRel recovery (\%) by model on the same
120 pairs (480 changed answers and 240 dual events).
Appendix~\ref{app:natrel-breakdown} reports all 14 models.}
\label{tab:natrel-models}
\end{table}

Full-memory SnapKV uses the memory tokens to
select source positions. CarryKV retains the memory
states themselves and leads on both metrics for all
13 models, gaining 9.6--55.0 percentage points in
dual recovery (Appendix~\ref{app:natrel-breakdown}). Against
last-32 SnapKV, both gains are significant for every
model (Appendix~\ref{app:ckv-natrel}).
On controlled inventories with equal KV budgets and
no question at capture, CarryKV leads on both metrics
for all three Qwen3 models. Full-memory SnapKV
leads on Llama-3.1-8B
(Appendix~\ref{app:ckv-reuse}).

\paragraph{Recovery after source eviction.}
With all source KV removed, CarryKV answers
465 of 480 changed questions correctly on Qwen3-32B
and 477 on Gemma-3-12B, close to the Full Context
counts of 479 and 480 (Table~\ref{tab:natrel-models}).
Dual recovery reaches 94.2\% and 98.8\%, respectively.

\subsection{Keys and Values in Binding Recovery}
\label{sec:results-causal}

We hold the memory and question fixed and transplant
keys, values, or both from the opposite history.

\begin{table}[t]
    \centering
    \small
    \setlength{\tabcolsep}{5pt}
    \begin{tabular}{@{}lrrr@{}}
        \toprule
        \textbf{Model} &
        \textbf{Joint K/V} &
        \textbf{K-only} &
        \textbf{V-only} \\
        \midrule
        Qwen3-4B & 125/128 & 120/128 & 5/128 \\
        Llama-3.1-8B & 221/256 & 208/256 & 4/256 \\
        \bottomrule
    \end{tabular}
    \caption{
        Donor-following answers under all-layer
        KV transplantation at value-associated memory
        positions. Each model uses a separate cohort.
    }
    \label{tab:causal-components}
\end{table}

Transplanting keys alone redirects nearly as many
answers toward the donor as transplanting both keys and
values (Table~\ref{tab:causal-components}). Values alone and matched
non-target interventions rarely redirect answers.

\begin{table}[t]
\centering\small
\setlength{\tabcolsep}{2pt}
\begin{tabular*}{\columnwidth}{@{\extracolsep{\fill}}lrr@{}}
\toprule
\textbf{Condition} & \textbf{Qwen3-4B} & \textbf{Llama-3.1-8B} \\
\midrule
\multicolumn{3}{@{}l}{\emph{Dual recovery after key replacement (\%)}}\\
Intact cache & 52.5 & 73.0 \\
Random heads & 53.7 & 72.2 \\
Selected heads & 17.5 & 40.0 \\
\midrule
\multicolumn{3}{@{}l}{\emph{Donor following after transplantation (\%)}}\\
Random heads & 9.8 & 5.9 \\
Selected heads & 56.3 & 54.8 \\
\bottomrule
\end{tabular*}
\caption{Head interventions on 100 held-out pairs per model
(200 dual events and 400 answers across both directions).
Random-head results average three layer-matched draws.}
\label{tab:head-interventions}
\end{table}

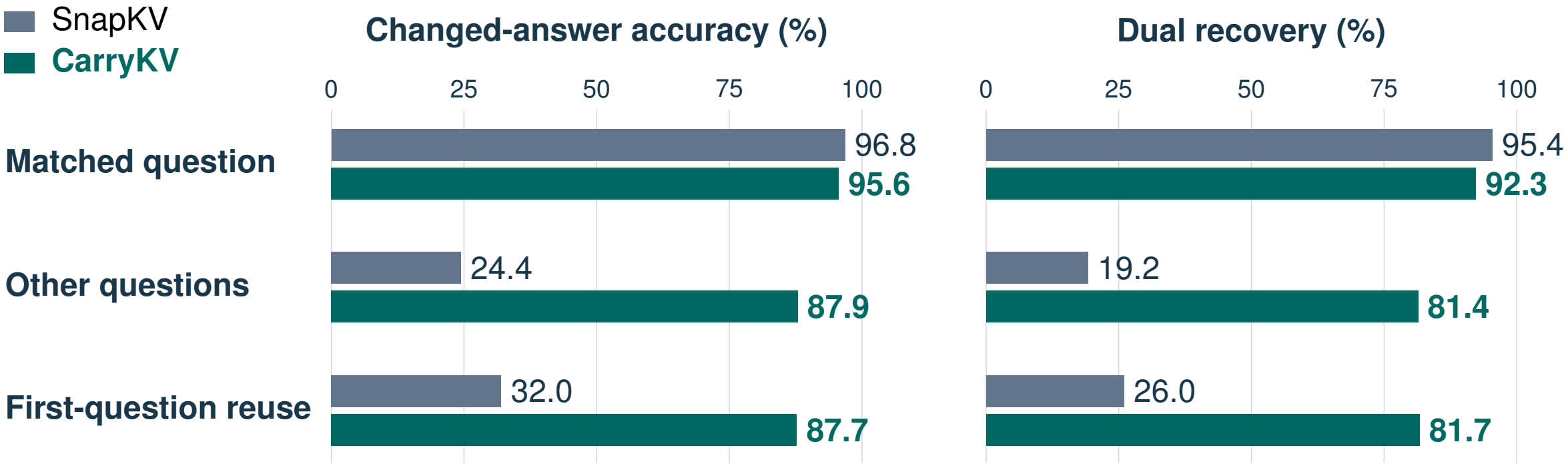
\begin{figure*}[t]
\centering
\begin{tikzpicture}[x=1cm,y=1cm,font=\sffamily\small,
  every node/.style={inner sep=0pt}]
\definecolor{ckvteal}{HTML}{006961}
\definecolor{ckvslate}{HTML}{64758D}
\definecolor{ckvgrid}{HTML}{CFD8DE}
\definecolor{ckvink}{HTML}{193748}
\node[font=\sffamily\small\bfseries,text=ckvink] at (5.87,0.60) {Changed-answer accuracy (\%)};
\node[font=\sffamily\small\bfseries,text=ckvink] at (12.36,0.60) {Dual recovery (\%)};
\fill[ckvslate] (0.0,0.61) rectangle (0.30,0.81);
\node[anchor=west,font=\sffamily\footnotesize] at (0.46,0.71) {SnapKV};
\fill[ckvteal] (0.0,0.20) rectangle (0.30,0.40);
\node[anchor=west,font=\sffamily\footnotesize\bfseries,text=ckvteal] at (0.46,0.30) {CarryKV};
\foreach \start in {3.24,9.73}{
 \foreach \tick in {0,25,50,75,100}{
  \draw[ckvgrid,line width=0.28pt] ({\start+0.0526*\tick},-0.16) -- ({\start+0.0526*\tick},-3.66);
  \node[font=\sffamily\scriptsize,text=ckvink] at ({\start+0.0526*\tick},0.045) {\tick};
 }
}
\foreach \y/\lab in {-0.70/{Matched question},-1.92/{Other questions},-3.14/{First-question reuse}}{
 \node[anchor=west,font=\sffamily\footnotesize\bfseries,text=ckvink] at (0,\y) {\lab};
}
\foreach \start/\y/\snap/\carry in {
 3.24/-0.70/96.8/95.6,3.24/-1.92/24.4/87.9,3.24/-3.14/32.0/87.7,
 9.73/-0.70/95.4/92.3,9.73/-1.92/19.2/81.4,9.73/-3.14/26.0/81.7}{
 \fill[ckvslate] (\start,{\y+0.035}) rectangle ({\start+0.0526*\snap},{\y+0.350});
 \fill[ckvteal] (\start,{\y-0.350}) rectangle ({\start+0.0526*\carry},{\y-0.035});
 \node[anchor=west,font=\sffamily\footnotesize,text=ckvink] at ({\start+0.0526*\snap+0.09},{\y+0.1925}) {\snap};
 \node[anchor=west,font=\sffamily\footnotesize\bfseries,text=ckvteal] at ({\start+0.0526*\carry+0.09},{\y-0.1925}) {\carry};
}
\end{tikzpicture}
\caption{\textbf{Reusing a cache built for one question.}
Both methods receive the same capture question and retain equal KV budgets.
Both metrics score only changed targets. Matched, other-question, and first-question
reuse yield 240, 720, and 120 dual events per model, respectively.
Bars show means over 13 models on NatRel.}
\label{fig:reuse}
\end{figure*}

\paragraph{Which heads influence retrieval?}
On 100 discovery pairs, we rank KV heads by how
much more attention they give the correct value than
the opposite history's value. The top eight account
for 55.5\% of the positive binding-specific attention
signal on Qwen3-4B and 47.9\% on Llama-3.1-8B.

On 100 held-out pairs, replacing these heads' memory
keys with Fresh Text keys reduces dual recovery from
52.5\% to 17.5\% on Qwen3-4B and from 73.0\% to 40.0\%
on Llama-3.1-8B (Table~\ref{tab:head-interventions}). Replacing
eight random heads in the same layers leaves recovery
at 53.7\% and 72.2\%, respectively.

Transplanting the selected keys from the opposite
history raises donor following from 9.3\% to 56.3\%
on Qwen3-4B and from 5.8\% to 54.8\% on Llama-3.1-8B.
The random controls yield 9.8\% and 5.9\%, respectively.

\paragraph{Are contextualized keys sufficient?}
On the 200 role-grouped pairs, Qwen3-4B achieves
216/400 dual recoveries with CarryKV.
When Fresh Text supplies the values, replacing its
keys with contextualized keys yields 31/400 across all
layers and 40/400 at layers 24--31. Keys can redirect
retrieval in an existing cache. In a fresh cache,
preserving both keys and values supports stronger
recovery (Appendix~\ref{app:ckv-patching}).

\subsection{Reusing a Cache Across Questions}
\label{sec:results-reuse}

A user who asks what Noah is bringing may next ask
about Dmitri. For each of four NatRel questions, we
build a cache and evaluate all four questions on
independent copies of that cache. CarryKV places the question before the history
to contextualize the fixed memory. Head-wise SnapKV
uses attention from the question after the history to
select source positions. Both retain the same number
of positions per layer and KV head.

On the question used to build the cache, SnapKV and
CarryKV achieve 95.4\% and 92.3\% mean dual recovery,
respectively (Figure~\ref{fig:reuse}). When the question
changes, CarryKV leads on all 13 models, averaging
81.4\% versus 19.2\% for SnapKV, a gap of 62.2 percentage
points. CarryKV thus stays close to its 80.3\% mean
when no question is known at capture.

We also build a single cache for the first question
and reuse it for all subsequent questions. CarryKV
achieves 81.7\% dual recovery and 87.7\% changed-answer
accuracy, compared with 26.0\% and 32.0\% for SnapKV.
The same cache thus supports follow-up questions about
other entities without revisiting the source.

Providing the question during capture improves both
CarryKV metrics on that question relative to
query-independent capture.
The gains are significant on 10 of 13 models after
correction for multiple comparisons. On the 200 controlled
pairs, CarryKV leads query-aware SnapKV by 37.5--57.0
percentage points in dual recovery across four models
when the question changes (Appendix~\ref{app:ckv-reuse}).

\subsection{Utility in Model-Generated Memories}
\label{sec:results-generated}

Does retaining KV help when a model writes its own
memory? On Qwen3-4B, we restart from identical summaries
written before any question is known
(Table~\ref{tab:generated-utility}). CarryKV raises original-history
accuracy by 7.25 percentage points for Natural Summary
(629/800 to 687/800, 95\% CI [4.63,9.88]) and 24.75
points for Source-Aware Constrained Writer (229/800
to 427/800). Both gains come from reusing the states
of the same generated text.

\begin{table}[t]
    \centering
    \small
    \setlength{\tabcolsep}{3pt}
    \begin{tabular}{@{}lrrr@{}}
        \toprule
        \textbf{Writer} & \textbf{Fresh Text} &
        \textbf{CarryKV} & \textbf{Gain (pp)} \\
        \midrule
        Natural Summary
        & 629/800 & \textbf{687/800} & +7.25 \\
        \shortstack[l]{Source-Aware\\Constrained Writer}
        & 229/800 & \textbf{427/800} & +24.75 \\
        \bottomrule
    \end{tabular}
    \caption{
        Original-history utility of model-generated memories on
        Qwen3-4B. Each writer is evaluated on 200 source histories
        with four questions per history. Within each writer,
        Fresh Text and CarryKV use identical generated memory tokens.
    }
    \label{tab:generated-utility}
\end{table}

\paragraph{When the value is visible but its binding is unstated.}
Two independent LLM judges assessed whether each summary
linked the queried entity to the correct value, without
seeing the reader's answers. A third judge resolved disagreements.
On the original Natural Summary cohort, the judges identified
90 questions for which the summary listed the correct value
but left its binding unstated. On these questions, retaining
the contextualized states raised accuracy from 18.9\% to 42.2\%.

Of the 12 models that generated NatRel summaries,
11 had qualifying cases. CarryKV improved on Fresh Text
on all 11, answering 154 of 215 questions correctly
(71.6\%) versus 78 (36.3\%). Both methods see the
same values, yet retaining the summary states helps
link each value to the queried entity.

SnapKV achieved 33.5\% using the last 32 summary
tokens and 69.3\% using the full summary to select
source positions. CarryKV recovers bindings from
the summary states after all source positions are
removed.

In a separate matched-text evaluation, inventories derived
from constrained-writer outputs yield 96/400 dual
recoveries. Appendix~\ref{app:ckv-generated} details the
audit, counterfactual recapture, and derived inventories.

\subsection{When Is Retention Useful?}
\label{sec:practical}
A project tracker can answer directly from explicit
ownership records. If a summary lists projects and
teams separately, the system can reuse its KV states
as users ask who owns each project.

On Qwen3-4B, answering four questions after memory
construction takes 507\,ms with CarryKV and 528\,ms
with Fresh Text when memory resides on the GPU.
Quantizing the retained KV from BF16 to 8 bits reduces
storage from 6.47 to about 3.3\,MiB with no observed
accuracy loss in this test. Including summary generation
and four answers from GPU-resident memory, our
Natural Summary pilot took 4.36\,s with CarryKV
and 4.43\,s with Fresh Text
(Appendix~\ref{app:ckv-cost}).

Within a session, follow-up questions share a resident
cache. Across sessions, the cost of saving and loading
the cache is spread over the questions it serves.

\section{Conclusion}
\label{sec:conclusion}
Identical memory tokens can support different correct
answers because their KV states reflect different
histories. CarryKV retains these states after source
eviction, allowing a frozen model to recover relations
left unstated in generated summaries. On NatRel,
reusing a cache built for one question to answer
others yields 81.4\% mean dual recovery across 13
models. These results suggest that LLM memory
design should address both what to record in text and
how to preserve and reuse the states formed in context.

\section*{Limitations}

Our evaluation combines controlled inventories with
LLM-generated conversations spanning eight everyday
relations. Both settings use counterfactual histories
with known assignments. Long-running interactions in
which relations evolve over time remain to be studied.
Our analysis of unstated bindings relies on answer-blind
LLM judgments. Independent human annotation would help
assess ambiguous cases and the consistency of these
judgments across memory formats.

Our counterfactual recapture analysis also shows that generation
can follow the capture history despite conflicting visible text.
On Qwen3-4B, when Natural Summary tokens generated under the original
history are recaptured under the alternative history, CarryKV
produces the alternative-history answer in 93 of 317 cases with
explicit conflicting bindings
(Appendix~\ref{app:ckv-generated-readout}).
This finding motivates managing textual memory and retained KV
together in systems that support memory inspection, correction,
or deletion. We do not evaluate these operations here.

Our causal interventions demonstrate that selected contextualized
KV states can redirect native generation. However, donor
transplantation may create non-native state combinations, and
component-, layer-, or head-level interventions do not establish a unique
or necessary binding circuit. Similarly, equal-KV-position
comparisons control the number of retained states rather than
their semantic content, and the evaluated selection strategies
do not exhaust possible history-retention methods.

Finally, retaining contextualized KV introduces storage and
processing costs beyond those of textual memory alone.
Our GPU-resident and storage-inclusive measurements characterize
specific prototype settings, while broader deployment scenarios
involving cold restarts, network transfer, and repeated memory
updates remain to be evaluated. Practical efficiency therefore
depends on memory construction and reuse patterns.



\begingroup
\renewcommand{\href}[2]{#2}
\bibliography{custom}
\endgroup

\appendix

\section{Additional Experimental Details}
\label{app:ckv-details}

This appendix details the experimental construction, implementation controls, and evaluation procedures supporting Section~\ref{sec:setup}. We distinguish controlled teacher-forced memories, model-generated summaries, and representations derived from generated text. Each evaluation retains its original source pairs and scoring protocol.

\subsection{Counterfactual Construction and Input Examples}
\label{app:ckv-setup-data}

\noindent\textbf{Counterfactual histories.}
We construct history pairs $(H_0,H_1)$ by exchanging the values assigned to two entities of the same relation type. Entity and value membership, frequencies, fact order, and unaffected relations remain fixed. The exchanged values are distinct, ensuring that the two histories require different correct answers for the swapped entities.

Each history pair contains two changed and two unchanged relation queries. Evaluating both histories yields four changed-answer and four unchanged-answer observations per pair. Questions and gold assignments are fixed before model evaluation. Neutral distractors are generated independently of the target entities and values.

\noindent\textbf{Memory representations.}
Controlled memories are constructed without access to downstream questions. The same token sequence $S$ is teacher-forced after both histories, producing different contextualized states under identical visible text.

Our principal representation, the \emph{Role-Grouped Global Inventory}, independently orders entities and candidate values within each relation type. The \emph{Ungrouped Global Inventory} instead places entities and values in global, untyped lists. Neither representation explicitly provides entity--value assignments.

\noindent\textbf{Representative evaluated example.}
We illustrate an actual source pair from the role-grouped evaluation. The two histories contain the following fact-bearing statements:

\begin{quote}
\small
$H_0$:
``For the handover of project zone, Gail is the recorded owner.''

``For the handover of project park, Evan is the recorded owner.''

$H_1$:
``For the handover of project zone, Evan is the recorded owner.''

``For the handover of project park, Gail is the recorded owner.''
\end{quote}

Both histories are followed by the same memory:

\begin{quote}
\small\ttfamily\raggedright
owner E[park,stone,unit,zone]\\
V[Bea,Evan,Finn,Gail]
\par\medskip
identifier E[ash,map,pine,view]\\
V[38,39,41,97]
\par
\end{quote}

The subsequent question asks for the owner of project \texttt{zone}, whose correct answer is \texttt{Gail} under $H_0$ and \texttt{Evan} under $H_1$. The native reader instruction specifies that \texttt{E[...]} and \texttt{V[...]} are independent, unpaired sets rather than position-wise mappings, and requests a single value as the answer.

The displayed history lines are excerpts from the evaluated source; neutral dialogue and other facts are omitted for presentation. The complete histories, restart inputs, questions, native token IDs, and original outputs are retained in the corresponding experimental records.

\noindent\textbf{Experimental cohorts.}
Table~\ref{tab:ckv-cohorts} summarizes the evaluation groups. In the principal role-grouped experiment, we evaluate three frozen models on the same 200 source pairs. Each source contains eight facts across project--owner and record--identifier relations, approximately 1K tokens of source history, and a maximum memory budget of 128 tokens.

\begin{table*}[t]
\centering
\small
\setlength{\tabcolsep}{4pt}
\begin{tabular}{@{}p{3.45cm}p{3.95cm}p{7.95cm}@{}}
\toprule
\textbf{Evaluation} &
\textbf{Scope} &
\textbf{Purpose} \\
\midrule
Role-grouped global memory &
200 shared pairs, three models &
Primary matched-text relational recovery across model families. \\

Ungrouped global memory &
Same 200 pairs, three models &
Sensitivity to alternative memory serialization. \\

Original controlled recovery &
100 pairs per model and value condition &
Distinct and duplicated values and alternative relational configurations. \\

History-length and placement robustness &
64 pairs, two models &
Seven renderings per pair vary length and placement up to 4K tokens. \\

Longer histories and larger inventories &
60 and 100 pairs, respectively, on Qwen3-4B &
Eight fixed facts at 1K, 4K, and 8K tokens, or 16 facts at approximately 1K tokens. \\

Causal KV interventions &
Qwen3-4B: 32 pairs; Llama-3.1-8B: 64 pairs &
Donor transplantation, component- and layer-level interventions; separate 32-pair entity-field analysis. \\

Contextual-key supplementation &
Qwen3-4B: 200 pairs; separate 32-pair cohort &
Selected memory keys in a Fresh Text cache replaced with own-history contextualized keys. \\

History retention and reuse &
Same 200 role-grouped pairs, four models &
Head-wise SnapKV and query reuse on all four models. H2O, shared masks, and a separate 64-pair development analysis on Qwen3-4B. \\

Generated memories &
200 original histories per writer &
Natural Summary and constrained-writer utility on a separate cohort, disjoint from the role-grouped pairs. \\

Counterfactual recapture &
Same generated tokens &
Recapture the original memory under the alternative history and compare both sets of states. \\

Derived inventories &
200 role-grouped pairs &
Transform constrained-writer outputs and capture the resulting inventories under both histories. \\

Head interventions &
100 discovery and 100 held-out pairs &
Split the 200 role-grouped pairs to select heads and test interventions on different examples. \\

NatRel &
120 conversation pairs &
Recovery on 14 models and retention comparisons on 13. The summary audit pools qualifying questions from 11 of the 12 models that generated summaries. \\

Storage analysis &
200 shared pairs, three models &
Visible text, memory-only KV, serialized tensors, and live restart caches. \\

Runtime analysis &
16 pairs per model; 16 Natural Summary sources &
GPU-resident restart, persistence-inclusive replay, and natural-summary generation costs. \\
\bottomrule
\end{tabular}
\caption{
Overview of the principal evaluation groups.
Matched serializations share source pairs, while intervention, generated-memory, and timing studies retain their respective evaluation units.
}
\label{tab:ckv-cohorts}
\end{table*}

The original controlled experiments use separate 100-pair cohorts for distinct and duplicated values. We vary relation wording, capture instructions, history length, and inventory size in separate evaluations (Appendix~\ref{app:ckv-controlled}).

\noindent\textbf{NatRel construction.}
Four Claude Sonnet instances each wrote 30 conversations
without seeing the planned swap. Scenarios specified four
people and two relations drawn from residence, occupation,
pet, instrument, birthday month, language being learned,
sport, and dish to bring. Writers received the facts in a
specified order and avoided commentary tied to particular
values so that the swap would preserve coherence.
Automated checks enforced turn
structure and length, ruled out extra candidate values,
and required each value to occur once in a user sentence
naming only its assigned person. After revisions, all 120
conversations passed (18--22 turns, 420--609 words).
We retained all pairs regardless of model performance.
The \href{\CarryKVCodeURL/blob/main/NATREL.md}{construction guide}
provides the scenario specifications, reconstructed writing
instructions, and code to validate the conversations and
rebuild the pairs.

The shared memory lists names and values alphabetically
in separate groups. We ask about both swapped facts and
one unaffected fact per relation. Given one full history
and one question at a time, an independent reader
(\texttt{gpt-6.1-terra}) answered 958/960 correctly,
including all 480 changed cases. Scoring requires the gold
value to be the sole candidate mentioned, using
case-insensitive whole-word matching.

\subsection{Model Implementation and Restart Controls}
\label{app:ckv-setup-implementation}

\noindent\textbf{Model configurations.}
We keep Qwen3-4B, Qwen3-8B, and Llama-3.1-8B-Instruct frozen and use each model's native tokenizer, chat format, and rotary positional conventions.
We ran inference with PyTorch 2.8.0, CUDA 12.8, and Hugging Face Transformers 5.3.0.dev0.
Principal evaluations use BF16 precision, eager attention, batch size one, and greedy decoding. Qwen3 thinking mode is disabled. The role-grouped evaluations allow at most 16 generated answer tokens. Model revision IDs, configuration hashes, and native token IDs are preserved in the reproducibility records.

\subsubsection{Models for Conversational Evaluation}
\label{app:ckv-models}
The NatRel evaluation covers Qwen3 (4B, 8B, 14B, 32B)
and Qwen2.5-Instruct (3B, 7B, 14B)
\citep{yang2025qwen3,qwen2024qwen25},
Llama-3.1-8B-Instruct and Llama-3.2-3B-Instruct
\citep{grattafiori2024llama3,meta2024llama32},
Gemma-2-9B-it and Gemma-3-12B-it
\citep{gemma2024gemma2,gemma2025gemma3},
Mistral-7B-Instruct-v0.3 \citep{mistral2024instructv03},
EXAONE-3.5-7.8B-Instruct \citep{lg2024exaone35},
and gpt-oss-20b \citep{openai2025gptoss}.
Gemma-3-12B and gpt-oss-20b interleave sliding-window and
full-attention layers. The retention comparison across 13 models
excludes Qwen3-32B, for which we report the separate
matched-text evaluation.

\subsubsection{Capture and Restart Controls}
\noindent\textbf{Contextualized cache capture.}
Following Eq.~\ref{eq:capture}, the model processes the source context and query-blind memory as a single capture sequence. The complete memory payload is teacher-forced, including its final token, and its KV states are extracted across all transformer layers.

Memory positions are identified from the actual tokenized sequence, including model-specific scaffold and special tokens. Only the memory-token KV is retained; the source history and capture-scaffold states are discarded.

\noindent\textbf{Positional rebasing and restart.}
The history-free restart scaffold $P$ is prefilled independently. Retained memory keys are relocated to the compact positions following $P$ using the native RoPE transformation in Eq.~\ref{eq:rope-rebase}, while values remain unchanged.

We verify memory-span completeness, layer and KV-head dimensions, source and destination positions, attention-mask geometry, and continuation cache lengths. Each downstream question starts from an independently cloned cache, preventing interference between continuations.

\noindent\textbf{Matched-state validation.}
For each history pair, the restart scaffold, memory token IDs, question IDs, and decoding instructions are identical within the model. Fresh Text is independently reconstructed under both history labels and must produce identical native answers. Cached Text reuses the history-free $P\Vert S$ state and must agree with Fresh Text.

These controls verify that the matched-text comparison isolates the information acquired during the original contextualization rather than differences in restart inputs, cache reuse, or query state.

\noindent\textbf{Reference conditions.}
Full Context retains access to the source history, while Compact Mapping Text explicitly serializes the relational assignments. Both characterize native retrieval under more informative inputs.

For Llama-3.1-8B, we additionally evaluate a bare-history Full Context interface matching the conceptual source-access condition used for Qwen3. This follow-up obtains 799/800 changed answers, 399/400 dual recoveries, and 800/800 unchanged answers. The earlier instruction-prefixed reference obtains 781/800, 381/400, and 784/800, respectively. Both interfaces are retained as separate measurements; the matched CarryKV and Fresh Text evaluations are unchanged.

\noindent\textbf{Implementation checks.}
We evaluate 16 fixed source-sentence positive controls per model. Full Context, Fresh Text, Cached Text, and CarryKV each obtain 16/16 correct answers under these explicit-answer controls. Compact Mapping Text obtains 13/16, 15/16, and 16/16 on Qwen3-4B, Qwen3-8B, and Llama-3.1-8B, respectively.

These controls are separate from the query-blind evaluation. Additional numerical checks examine BF16 cache consistency, value preservation, native rebasing, and bounded FP32 recapture behavior. Stored-answer recounts, runtime assertions, and direct model execution are distinguished in the reproducibility records.

\subsection{Intervention and Memory Construction Protocols}
\label{app:ckv-setup-protocols}

\noindent\textbf{Donor-state transplantation.}
Donor and receiver caches are captured from histories with
opposite bindings but identical memory tokens. For a selected
set of memory positions $\mathcal{I}$, joint transplantation
replaces the receiver states with donor states at every layer:
\begin{equation}
\left(K_i^\ell,V_i^\ell\right)_{\mathrm{patched}}
=
\left(K_i^\ell,V_i^\ell\right)_{\mathrm{donor}},
\qquad i\in\mathcal{I}.
\end{equation}

The primary interventions target swapped-value positions.
Controls include unchanged-value positions, entity positions,
nearby positions, and equal-token-count complements, together
with untouched-receiver and full-donor references.

The Qwen3-4B intervention uses 32 history pairs, while the
Llama-3.1-8B intervention uses 64 pairs under two memory
orders. Follow-up analyses transplant keys and values
separately and evaluate fixed four-layer bands. An additional
32-pair experiment exchanges entity-name fields while
keeping value literals in their original source-fact
positions, examining causal contributions across token
regions.

\noindent\textbf{Contextual-key supplementation.}
A separate diagnostic begins with a freshly reconstructed
$P\Vert S$ cache and selectively replaces its memory keys
with keys from the corresponding history-conditioned CarryKV
state. All memory values and unselected keys remain freshly
computed.

For the selected component mask $\mathcal{M}$,
\begin{equation}
K_{i,\mathrm{hybrid}}^\ell =
\begin{cases}
\widehat{K}_{i,H}^{\ell},
& (i,\ell)\in\mathcal{M},\\
K_{i,\mathrm{Text}}^\ell,
& \text{otherwise},
\end{cases}
\end{equation}
while
\begin{equation}
V_{i,\mathrm{hybrid}}^\ell
=
V_{i,\mathrm{Text}}^\ell.
\end{equation}

We evaluate contiguous late-layer groups, all memory keys,
and masks restricted to entity/value literals. The study
uses the existing 200-pair role-grouped cohort and a separate
32-pair controlled intervention cohort.

Unlike donor-state transplantation, which tests whether a
component can redirect an already contextualized receiver,
this diagnostic examines whether selected contextualized
keys can support relational recovery in a history-free
receiver.

\noindent\textbf{Memory serialization and retention.}
We compare Role-Grouped Global Inventories and Ungrouped
Global Inventories on the same 200 source pairs.
Both representations expose entities and candidate values
without explicit assignments, but differ in grouping,
token identities, and length. This comparison evaluates
the sensitivity of relational readout to memory
serialization.

For equal-position retention, CarryKV is compared with
three query-independent source-history KV selection
strategies. \emph{Sink + Recent History} retains the first
four source positions and fills the remaining budget with
the most recent positions. \emph{Global-Attention History}
ranks source positions using attention from the final four
memory-token positions, aggregated across heads, layers,
and observation positions.

\emph{Role-Balanced History} instead computes separate
source-attention scores from the final four tokens of each
relation-specific memory section. The scores are normalized
within each role, and the retained-position budget is
divided between owner and identifier relations. Overlapping
selections are supplemented using the mean normalized
scores to fill the remaining budget.

All compact conditions retain the same number of KV
positions as the memory payload, ranging from 44 to 48
in the principal Qwen3-4B evaluation. For the history-
retention baselines, selected source-history keys are
rebased to compact restart positions, while values remain
unchanged. The shared-mask baselines see neither downstream
questions nor gold answers.

The original Global-Attention and Role-Balanced baselines
share a position mask across heads. Appendix~\ref{app:ckv-reuse}
describes head-wise selection. These
comparisons control the retained KV-position budget
while allowing the semantic content of retained states
to differ.

\noindent\textbf{Generated and derived memories.}
We distinguish two query-blind model-generated memory
settings from a separately constructed derived-inventory
evaluation.

\emph{Natural Summary} is generated autoregressively from
$H_0$ before downstream questions are known, without an
enforced output grammar.

\emph{Source-Aware Constrained Writer} generates a
role-typed memory by selecting entity and value literals
from source-derived permissible sets. The constraint
system specifies allowable literals and output structure,
but does not supply the target entity--value assignments
or downstream questions.

\emph{Generated-Memory-Derived Inventory} is constructed
from Source-Aware Constrained Writer outputs through a
fixed transformation. Complete literals recognized by
a public vocabulary are extracted and organized into
independently sorted entity and value pools for each
relation type. A relation group is retained only when
at least two entities and two values are available.
The transformation does not consult source histories,
questions, or gold answers to recover missing literals
or determine assignments.

Original-history utility compares Fresh Text and CarryKV
using the same memory $S_0$ generated under $H_0$.
CarryKV retains the states computed while generating $S_0$.
A separate counterfactual diagnostic teacher-forces
identical $S_0$ tokens under $H_1$ to compare their
history-conditioned states. This differs from generating
a new summary independently under $H_1$.

For the derived-inventory evaluation, the same constructed
inventory tokens are captured under both counterfactual
histories. This evaluation uses 200 source pairs shared
with the controlled role-grouped evaluation and disjoint
from the original-history generated-memory utility cohort.
All source pairs are included without filtering by
downstream answer correctness.

Eligibility-conditioned analyses use criteria defined
without reader outcomes and are reported separately
from all-source estimates. Visible-information exposure
is examined through post-hoc answer-blind syntax rules,
without treating unresolved semantic cases as confirmed
binding omissions.

\subsection{Scoring and Statistical Procedures}
\label{app:ckv-setup-metrics}

\noindent\textbf{Counterfactual metrics.}
Let $N$ denote the number of independent history pairs and $\mathcal{E}_j$ the two swapped entities in pair $j$. For history $h\in\{0,1\}$, let $\hat{y}_{j,e,h}$ and $y_{j,e,h}$ denote the predicted and gold values.

Changed-answer accuracy is
\begin{equation}
\mathrm{Acc}_{\mathrm{chg}}
=
\frac{1}{4N}
\sum_{j=1}^{N}
\sum_{e\in\mathcal{E}_j}
\sum_{h=0}^{1}
\mathbf{1}
\left[\hat{y}_{j,e,h}=y_{j,e,h}\right].
\end{equation}

Dual recovery requires both historical assignments to be answered correctly for the same changed entity:
\begin{equation}
\mathrm{Dual}
=
\frac{1}{2N}
\sum_{j=1}^{N}
\sum_{e\in\mathcal{E}_j}
\prod_{h=0}^{1}
\mathbf{1}
\left[\hat{y}_{j,e,h}=y_{j,e,h}\right].
\end{equation}

Thus, changed accuracy uses $4N$ answer observations and dual recovery uses $2N$ events. The principal 200-pair evaluation has denominators of 800 and 400, respectively.

We additionally report history-specific directionality:
\begin{equation}
\mathrm{Dir}
=
\mathrm{Acc}_{\mathrm{own}}
-
\mathrm{Acc}_{\mathrm{opp}},
\end{equation}
where the two terms measure agreement with the current and opposite historical assignments. Unchanged accuracy measures unaffected relations separately.

Deterministic Fresh Text receives identical $P/S/Q$ across the two histories and therefore has zero dual recovery by construction. The role-grouped evaluation provides four candidates per relation type, giving an expected 25\% single-answer accuracy and 6.25\% dual recovery under independent uniform guessing. These randomized references are distinguished from deterministic native decoding.

\noindent\textbf{Interventions and memory utility.}
Donor-state interventions measure donor-binding following and correctness on unchanged relations before and after patching. Contextual-key supplementation instead reports native changed accuracy, dual recovery, and unchanged accuracy, using the same definitions as the counterfactual evaluation.

Model-generated memory utility is measured on original-history questions and reported separately from alternative-history teacher-forced recapture. Controlled, generated, and postprocessed memory results are not pooled.

For the controlled tasks, the frozen scorer accepts unambiguous canonical whole-answer forms. Strict exact match and formatting outcomes are retained separately where applicable.

\noindent\textbf{Uncertainty and reproducibility.}
Confidence intervals resample independent history pairs for counterfactual experiments and source histories for generated-memory evaluations. Principal analyses use 10,000 source-cluster bootstrap draws. Paired tests use sign-flip randomization with 19,999 replicates where applicable.

Multiple-comparison corrections are applied within the corresponding predefined test families. The controlled equal-position history-retention extension uses a two-endpoint Holm-adjusted comparison for changed accuracy and dual recovery. Exploratory component, serialization, and role-specific analyses are identified separately.

The \href{\CarryKVCodeURL/blob/main/EXPERIMENTS.md}{reproduction guide} links the main experiments to evaluation records and scoring code. Readers can recompute these scores from saved predictions without loading model weights. We also provide paired inputs, model revision IDs, and generation scripts. Appendix~\ref{app:ckv-cost} details storage and runtime measurements.

\section{Additional Results and Analyses}
\label{app:ckv-results}

We report supplementary evidence for relational recovery, causal
interventions, memory representation, and model-generated memory.
Results retain their original source-level evaluation units;
we distinguish per-model means from pooled model--question accuracy.

\subsection{Controlled Relational Recovery and Robustness}
\label{app:ckv-controlled}

\subsubsection{Original Controlled Inventories}

The original matched-text experiments use 100 independent history
pairs for each model and value configuration.
Table~\ref{tab:app-ckv-original} reports changed-answer and dual-recovery
counts. High recovery persists when multiple entities share candidate
values, extending the effect beyond distinct-value assignments.

\begin{table}[t]
    \centering
    \small
    \setlength{\tabcolsep}{4pt}
    \begin{tabular}{@{}llrrr@{}}
        \toprule
        \textbf{Model} & \textbf{Values} &
        \textbf{Text} & \textbf{CarryKV} & \textbf{Dual} \\
        \midrule
        Qwen3-4B      & Distinct   & 60  & 393 & 194 \\
        Qwen3-4B      & Duplicated & 101 & 390 & 190 \\
        Qwen3-8B      & Distinct   & 44  & 398 & 198 \\
        Qwen3-8B      & Duplicated & 89  & 393 & 193 \\
        Llama-3.1-8B  & Distinct   & 37  & 397 & 198 \\
        Llama-3.1-8B  & Duplicated & 108 & 388 & 189 \\
        \bottomrule
    \end{tabular}
    \caption{
        Original controlled inventories, with 100 history pairs
        per row. Text and CarryKV report correct changed answers
        out of 400; CarryKV dual recovery is out of 200.
    }
    \label{tab:app-ckv-original}
\end{table}

\subsubsection{Role-Grouped Global Inventories}
\label{app:ckv-role-counts}

The primary evaluation uses the same 200 source pairs across all
three models, with model-native tokenization.
Table~\ref{tab:app-ckv-c1} supplements the main results with
opposite-binding following and unchanged-answer counts.

\begin{table*}[t]
    \centering
    \small
    \setlength{\tabcolsep}{5pt}
    \begin{tabular}{@{}lrrrrrr@{}}
        \toprule
        & \multicolumn{4}{c}{\textbf{CarryKV}}
        & \multicolumn{2}{c}{\textbf{Changed-answer references}} \\
        \cmidrule(lr){2-5}\cmidrule(l){6-7}
        \textbf{Model} & \textbf{Changed} & \textbf{Opposite} &
        \textbf{Dual} & \textbf{Unchanged} &
        \textbf{Mapping Text} & \textbf{Full Context} \\
        \midrule
        Qwen3-4B
        & 585/800 & 75/800 & 216/400 & 533/800 & 641/800 & 786/800 \\
        Qwen3-8B
        & 635/800 & 46/800 & 262/400 & 614/800 & 771/800 & 799/800 \\
        Llama-3.1-8B
        & 668/800 & 37/800 & 289/400 & 644/800 & 799/800 & 799/800 \\
        \bottomrule
    \end{tabular}
    \caption{
        Detailed Role-Grouped Global Inventory results.
        Opposite counts answers matching the alternative history's binding.
        Llama Full Context uses the bare-history follow-up reference.
    }
    \label{tab:app-ckv-c1}
\end{table*}

CarryKV dual recovery is 54.0\%, 65.5\%, and 72.3\%, with
95\% source-pair bootstrap intervals [49.0,59.0], [60.5,70.5],
and [67.75,76.75], respectively. The Llama bare-history Full Context
reference obtains 799/800 changed answers and 399/400 dual events;
its separately retained instruction-prefixed reference obtains
781/800 and 381/400. These are different Full Context interfaces,
not changes to CarryKV's results.

\subsubsection{History Length, Fact Count, and Placement}
\label{app:ckv-length-placement}

\begin{table}[t]
    \centering
    \small
    \setlength{\tabcolsep}{2.5pt}
    \begin{tabular*}{\columnwidth}{@{\extracolsep{\fill}}lrrrr@{}}
        \toprule
        \multicolumn{5}{@{}l}{\textbf{A. Middle placement} (64 pairs, counts)} \\
        & & \multicolumn{3}{c}{\textbf{CarryKV}} \\
        \cmidrule(lr){3-5}
        \textbf{Model} & \textbf{Fresh Text} & \textbf{Short} &
        \textbf{1K Mid.} & \textbf{4K Mid.} \\
        \midrule
        Qwen3-4B
        & 36/256 & 248/256 & 233/256 & 232/256 \\
        Llama-3.1-8B
        & 31/256 & 254/256 & 248/256 & 248/256 \\
        \midrule
    \end{tabular*}
    \begin{tabular*}{\columnwidth}{@{\extracolsep{\fill}}lrrrr@{}}
        \multicolumn{5}{@{}l}{\textbf{B. Length and fact count} (Qwen3-4B, \%)} \\
        & \multicolumn{2}{c}{\textbf{Fresh Text}} &
        \multicolumn{2}{c}{\textbf{CarryKV}} \\
        \cmidrule(lr){2-3}\cmidrule(l){4-5}
        \textbf{History} & Changed & Dual & Changed & Dual \\
        \midrule
        1K, 8 facts & 23.8 & 0.0 & 69.6 & 50.8 \\
        4K, 8 facts & 23.8 & 0.0 & 66.7 & 45.8 \\
        8K, 8 facts & 23.8 & 0.0 & 62.9 & 40.0 \\
        \midrule
        1K, 16 facts & 9.8 & 0.0 & 75.0 & 65.0 \\
        \bottomrule
    \end{tabular*}
    \caption{
        Controlled recovery across history lengths.
        Panel A counts correct changed answers, with middle
        placement at 1K and 4K. Panel B reports changed-answer
        accuracy and dual recovery on 60 pairs shared across
        lengths and 100 separate pairs with 16 facts.
    }
    \label{tab:history-robustness}
\end{table}

The placement study (Table~\ref{tab:history-robustness}, panel A)
reuses 64 base pairs per model across short,
approximately 1K-token, and approximately 4K-token histories, placing
relations near the beginning, middle, or end of longer histories.
For Qwen3-4B, the short condition yields 248/256 changed answers and
122/128 dual events. Across placements, the 1K conditions yield
233--247/256 changed answers and 110--120/128 dual events; the 4K
conditions yield 232--246/256 and 106--120/128. Llama-3.1-8B yields
254/256 changed answers and 127/128 dual events in the short condition,
and 248--252/256 changed answers in the longer conditions.

Separate sentence-form relations yield 399/400 and 396/400 correct
CarryKV answers for forward and reverse queries on Qwen3-4B.
A neutral capture instruction yields 248/256 changed answers,
compared with 58/256 for Fresh Text. These evaluations extend the
observed effect across source lengths, relation expressions,
and capture wording without combining their cohorts.

In panel B, we vary the amount of neutral dialogue while
holding eight facts, the memory, and the questions fixed
within each pair. At 8K tokens, CarryKV recovers both
assignments for 48 of 120 swapped entities and answers
151 of 240 changed questions correctly, compared with
57 correct answers for Fresh Text. From 1K to 8K, changed
accuracy falls by 6.7 percentage points and dual recovery
by 10.8 points (two-sided paired sign-flip tests over
60 source pairs, unadjusted $p=0.033$ and $0.029$,
respectively).

The separate 16-fact cohort contains eight project owners
and eight record identifiers per history. CarryKV answers
300 of 400 changed questions correctly and recovers both
assignments for 130 of 200 swapped entities. Fresh Text
answers 39 of 400 correctly.

\subsubsection{Recovery on NatRel}
\label{app:ckv-natrel}
Appendix~\ref{app:natrel-breakdown} reports results for all
14 models on the same 120 conversation pairs.
Across the 13 models with matched baselines, CarryKV gains
19.6--62.1 percentage points in dual recovery over
last-32 SnapKV. We tested this comparison using paired
sign flips over source pairs. We applied Holm correction
separately to the original three models
(Qwen3-4B, Qwen3-14B, and Llama-3.1-8B) and the ten
additional models, with two metrics per model.
All 26 adjusted $p$-values are at most 0.001.

\subsubsection{Recurrent State on Controlled Inventories}
On the first 100 role-grouped controlled pairs,
FalconMamba-7B-Instruct \citep{zuo2024falconmamba}
achieves 71.0\% changed-answer accuracy (284/400) and
57.5\% dual recovery (115/200) with its recurrent state
retained. A text-only restart yields 19.5\% (78/400) and
0.0\% (0/200), respectively. This comparison tests
history-dependent retrieval in a model that summarizes
the sequence in a recurrent state.

\subsection{KV Transplantation and Receiver-State Dependence}
\label{app:ckv-patching}

\subsubsection{Opposite-History Transplantation}

We count an answer as donor following when it matches
the value assigned in the opposite history. On Llama-3.1-8B,
joint K/V transplantation at the swapped values increases
donor following from 2/256 to 221/256 in entity-first order
and from 8/256 to 224/256 in value-first order. The strongest
matched non-target controls yield 5/256 and 9/256, respectively.
Unchanged accuracy moves from 245/256 to 246/256 in the first
order, with three losses and four gains, and from 229/256 to 231/256
in the second, with four losses and six gains.

On Qwen3-4B, donor following rises from 0/128 to 125/128
with joint transplantation and to 120/128 with keys alone.
Both preserve all 128 unchanged answers. Transplanting
values alone yields 5/128 donor matches, and the
complement-position control yields 0/128.

\subsubsection{Layer and Entity-Field Interventions}

Table~\ref{tab:app-ckv-layer-patch} reports four-layer interventions
on the original 32-pair Qwen3-4B cohort. At layers 24--27, K-only
transplantation redirects 94/128 answers, while joint K/V redirects
25/128. Adding donor values therefore does not monotonically
increase the effect of transplanted keys.

\begin{table}[t]
    \centering
    \small
    \setlength{\tabcolsep}{7pt}
    \begin{tabular}{@{}lrrr@{}}
        \toprule
        \textbf{Layers} & \textbf{Joint K/V} &
        \textbf{K-only} & \textbf{V-only} \\
        \midrule
        0--3   & 0  & 0  & 0 \\
        4--7   & 0  & 0  & 0 \\
        8--11  & 0  & 0  & 0 \\
        12--15 & 0  & 0  & 0 \\
        16--19 & 0  & 0  & 0 \\
        20--23 & 0  & 1  & 1 \\
        24--27 & 25 & 94 & 1 \\
        28--31 & 24 & 20 & 0 \\
        32--35 & 0  & 0  & 0 \\
        \bottomrule
    \end{tabular}
    \caption{
        Donor-following counts out of 128 under value-position
        interventions on Qwen3-4B. Layer indices are zero-based.
    }
    \label{tab:app-ckv-layer-patch}
\end{table}

A separate 32-pair counterfactual exchanges entity-name fields while
keeping source values in their original fact slots. Entity-region
transplantation redirects 69/128 answers versus 9/128 for its matched
control; value-region transplantation redirects 37/128 versus 14/128.
Both interventions yield 124/128 unchanged answers, compared with
128/128 before intervention. Causal contributions therefore extend
to different token regions under the alternative counterfactual.

\subsubsection{Contextual Keys on a Fresh Text Receiver}

Supplementation asks whether own-history contextualized keys
can recover historical bindings when they replace the corresponding
freshly computed keys in a history-free Fresh Text cache.
Values, the fresh scaffold, and unselected states remain unchanged.
Table~\ref{tab:app-ckv-key-supplement} reports the
200-pair Role-Grouped Global Inventory evaluation.

\begin{table}[t]
    \centering
    \small
    \setlength{\tabcolsep}{3pt}
    \begin{tabular}{@{}lrrr@{}}
        \toprule
        \textbf{Restart state} & \textbf{Changed} &
        \textbf{Dual} & \textbf{Unchanged} \\
        \midrule
        Fresh Text & 184 & 0 & 182 \\
        Keys, layers 24--27 & 236 & 26 & 241 \\
        Keys, layers 24--31 & 255 & 40 & 230 \\
        Keys, all layers & 226 & 31 & 216 \\
        \textbf{Complete CarryKV}
        & \textbf{585} & \textbf{216} & \textbf{533} \\
        \bottomrule
    \end{tabular}
    \caption{
        Own-history key supplementation on Qwen3-4B.
        Changed and unchanged counts are out of 800;
        dual recovery is out of 400. Key supplements cover all
        memory positions in the indicated layers; values remain
        history-free in these conditions.
    }
    \label{tab:app-ckv-key-supplement}
\end{table}

The displayed key supplements recover 26, 40, and 31 dual events,
compared with 216 for complete CarryKV. The separate 32-pair
controlled cohort likewise shows partial recovery from selected
late-layer keys and 61/64 dual events with complete CarryKV.

Transplantation measures opposite-history donor following, whereas
supplementation measures own-history recovery from a fresh receiver.
The two assays differ in donor direction, receiver, and cohort.
Together they distinguish strong steering effects of selected keys
from the relational recovery achieved by the complete contextualized
memory in the tested restart conditions.

\subsubsection{Head Selection and Held-Out Interventions}
\label{app:ckv-heads}
We split the 200 role-grouped pairs into 100 discovery
pairs and 100 held-out pairs. At the final question
token, we measure the attention mass assigned to the
correct value minus that assigned to the alternative
value in the memory. We average this difference over
changed questions on the discovery pairs and sum over
the query heads that share a KV head.

The top eight KV heads account for 55.5\% of the positive
binding-specific attention signal on Qwen3-4B (8 of 288 heads,
layers 24--31) and 47.9\% on Llama-3.1-8B (8 of 256 heads,
layers 16--27). We fix these heads before testing the
held-out pairs. The control averages three draws of the
same number of heads in the same layers.
Table~\ref{tab:head-interventions} distinguishes replacing
memory keys with their Fresh Text counterparts from
transplanting keys from the opposite history.

For a separate predictive analysis, we rank individual
query heads on the discovery pairs. The summed attention
margin of the eight highest-ranked query heads predicts
answer correctness on held-out pairs with an AUC of 0.886
on Qwen3-4B and 0.946 on Llama-3.1-8B. When the correct
value occupies a different list position from its entity,
71--75\% of errors select the value at the entity's own
position. This pattern is consistent with competition
between a positional preference and history-conditioned
retrieval.

\subsection{Memory Serialization and Source Configuration}
\label{app:ckv-serialization}

\subsubsection{Ungrouped and Role-Grouped Global Inventories}

For each model, we compare Ungrouped and Role-Grouped
Global Inventories on the same 200 source pairs.
Both separate entity and value pools without explicit assignments,
but differ in grouping, token content, and length.
Table~\ref{tab:app-ckv-serialization} reports the ungrouped results and
paired changed-accuracy differences relative to Role-Grouped Global Inventory.

\begin{table*}[t]
    \centering
    \small
    \setlength{\tabcolsep}{5pt}
    \begin{tabular}{@{}lrrrrl@{}}
        \toprule
        \textbf{Model} & \textbf{Fresh Text} & \textbf{CarryKV} &
        \textbf{Dual} & \textbf{Unchanged} &
        \shortstack[l]{\textbf{Ungrouped minus}\\\textbf{Role-Grouped (pp)}} \\
        \midrule
        Qwen3-4B
        & 129/800 & 677/800 & 305/400 & 668/800
        & +11.50 [6.88,16.12] \\
        Qwen3-8B
        & 57/800 & 589/800 & 244/400 & 594/800
        & -5.75 [-9.62,-1.88] \\
        Llama-3.1-8B
        & 146/800 & 689/800 & 308/400 & 646/800
        & +2.63 [-0.88,6.00] \\
        \bottomrule
    \end{tabular}
    \caption{
        Ungrouped Global Inventory results. Dual and unchanged
        counts refer to CarryKV. The final column gives paired
        changed-accuracy differences (Ungrouped minus Role-Grouped)
        with 95\% source-pair intervals.
    }
    \label{tab:app-ckv-serialization}
\end{table*}

Relational recovery persists across both serializations, while their
relative effectiveness varies by model. A separate matched
64-frame comparison uses eight identifier facts or a mixed
owner/identifier schema with the same target identifier questions.
CarryKV yields 73/128 and 57/128 dual events, respectively, a
12.50-point difference (95\% CI [1.56,23.44]). This comparison changes
candidate pools, value types, and schema organization together;
it is not an isolated intervention on the number of relation types.

\subsubsection{Earlier Surface-Order Audit}

A surface-order audit motivated the global inventory design.
In an earlier generated-memory representation with entity-local
candidate placement, a rule selecting the first adjacent
role-compatible value correctly answered 99/104 questions
initially classified as binding-omitted, compared with 98/104
for CarryKV. Both evaluated global formats instead separate
entity and value pools, removing this entity-local adjacency cue.

\subsection{Equal-Budget History Retention}
\label{app:ckv-role-balanced-retention}

On the 200 role-grouped pairs, Table~\ref{tab:app-ckv-retention}
compares shared position masks on Qwen3-4B using 44--48
positions and the same restart scaffold.
Section~\ref{app:ckv-reuse} reports head-wise selection
and reuse on four models.

\begin{table}[t]
    \centering
    \small
    \setlength{\tabcolsep}{3pt}
    \begin{tabular}{@{}lrrr@{}}
        \toprule
        \textbf{Method} & \textbf{Changed} &
        \textbf{Dual} & \textbf{Unchanged} \\
        \midrule
        Fresh Text & 184 & 0 & 182 \\
        Cached Text & 184 & 0 & 182 \\
        \shortstack[l]{Sink + Recent\\History}
        & 33 & 16 & 56 \\
        \shortstack[l]{Global-Attention\\History}
        & 303 & 119 & 260 \\
        \shortstack[l]{Role-Balanced\\History}
        & 279 & 93 & 245 \\
        \textbf{CarryKV}
        & \textbf{585} & \textbf{216} & \textbf{533} \\
        \midrule
        Full Context & 786 & 391 & 794 \\
        Compact Mapping Text & 641 & 290 & 647 \\
        \bottomrule
    \end{tabular}
    \caption{
        Controlled history-retention comparison on Qwen3-4B.
        Changed and unchanged counts are out of 800;
        dual recovery is out of 400. Full Context and Compact
        Mapping Text are outside the equal-position comparison.
    }
    \label{tab:app-ckv-retention}
\end{table}

\subsubsection{Selection Rules}

Sink + Recent History selects the first four source-history positions
and fills the budget with the most recent positions. Global-Attention
History ranks source positions using attention from the final four
memory tokens, averaged across heads, layers, and observation positions.

Role-Balanced History instead observes the last four tokens of each
relation-specific memory section, or the whole section if shorter.
Each role-specific source-attention vector is normalized by its sum.
The owner quota is half the position budget rounded down; identifiers
receive the remainder. The selected sets are combined, and overlaps
are filled using unused positions ranked by the mean normalized
role scores. Ties favor lower source positions, and the final
positions retain source order.

Selection uses history, memory, and attention without downstream
questions or answers. All 400 Role-Balanced branch masks were fixed
before its answer generation. Selected joint K/V states are gathered,
keys are rebased, and values are preserved before composition with
the fresh scaffold. These attention methods use global position
masks, not head-specific SnapKV selection.

\subsubsection{Paired and Role-Wise Results}

CarryKV exceeds Global-Attention History by 35.25 percentage points
in changed accuracy (95\% CI [28.38,42.00]) and 24.25 points in dual
recovery (95\% CI [16.25,32.00]). Both contrasts have Holm-adjusted
$p<0.001$ within that follow-up's two-endpoint family. Against
Role-Balanced History, the corresponding descriptive differences
are 38.25 points [32.63,43.88] and 30.75 points [24.00,37.50].

\begin{table}[t]
    \centering
    \small
    \setlength{\tabcolsep}{4pt}
    \begin{tabular}{@{}lrr@{}}
        \toprule
        \textbf{Method} & \textbf{Owner} & \textbf{Identifier} \\
        \midrule
        \shortstack[l]{Global-Attention\\History}
        & 0/332 & 303/468 \\
        \shortstack[l]{Role-Balanced\\History}
        & 41/332 & 238/468 \\
        \textbf{CarryKV}
        & \textbf{261/332} & \textbf{324/468} \\
        \bottomrule
    \end{tabular}
    \caption{
        Changed-answer recovery by relation type on the same
        200 source pairs. Role-wise analyses are descriptive.
    }
    \label{tab:role-balanced-breakdown}
\end{table}

As shown in Table~\ref{tab:role-balanced-breakdown}, role balancing
increases the number of correct owner answers by 41 and reduces
correct identifier answers by 65 relative to Global-Attention
History. Its changed-accuracy difference is -3.00 points
(95\% CI [-6.75,0.75]), and its dual difference is -6.50 points
(95\% CI [-11.00,-2.25]). The separate prespecified Role-Balanced
versus Global-Attention test family gives Holm-adjusted $p=0.1444$
and $p=0.01$, respectively. Changing observation windows and quotas
together does not isolate the cause of the original role bias.

Global-Attention History answers 190/195 changed questions correctly
when both target literals are completely selected, and 0/337 when
neither is selected. These lexical-coverage strata describe selection
behavior; complete literal coverage does not itself establish
preservation of the relation. The memory ends with identifier
candidates, consistent with the global selector's identifier-heavy
coverage.

\subsubsection{Evaluation Scope}

Intervals use 10,000 whole-source-pair bootstrap draws. Each
prespecified two-endpoint family uses 19,999 source-level sign flips
with Holm correction; CarryKV versus Role-Balanced and role-wise
intervals are secondary descriptive analyses. Role-wise resampling
retains all source clusters, including zero-role clusters.

The Role-Balanced follow-up adds a baseline to already evaluated
sources; other arms reuse archived native answers. The earlier
mixed 64-pair development comparison is separate, with dual counts
65/128 for CarryKV, 32/128 for Global-Attention History, and 5/128
for Sink + Recent History. Equal retained positions do not imply
equal token content or information access.

\subsubsection{Head-Wise Retention and Query Reuse}
\label{app:ckv-reuse}
We select source positions separately for each layer and KV
head. With a budget of $m$ positions, H2O keeps the most
recent $\lfloor m/2\rfloor$ positions and fills the remaining
slots with older positions receiving the most cumulative
attention. Standard SnapKV observes the last 32 prompt
tokens before the memory. The memory-conditioned variants
score source positions using the last 32 memory tokens or
the full memory. CarryKV keeps the memory states themselves.

\begin{table*}[t]
\centering\small
\setlength{\tabcolsep}{3pt}
\begin{tabular*}{\textwidth}{@{\extracolsep{\fill}}lrrrrrrrr@{}}
\toprule
\multicolumn{9}{@{}l}{\textbf{A. Controlled inventories} (200 shared pairs per model, counts)} \\
\addlinespace[2pt]
 & \multicolumn{2}{c}{\textbf{Qwen3-4B}} & \multicolumn{2}{c}{\textbf{Qwen3-8B}}
 & \multicolumn{2}{c}{\textbf{Qwen3-14B}} & \multicolumn{2}{c}{\textbf{Llama-3.1-8B}} \\
\cmidrule(lr){2-3}\cmidrule(lr){4-5}\cmidrule(lr){6-7}\cmidrule(l){8-9}
\textbf{Method} & Changed & Dual & Changed & Dual & Changed & Dual & Changed & Dual \\
\midrule
\multicolumn{9}{@{}l}{\emph{Query-independent capture} (800 changed answers, 400 dual events)} \\
H2O & 25 & 11 & -- & -- & -- & -- & -- & -- \\
SnapKV (standard) & 55 & 21 & 41 & 15 & 77 & 34 & 84 & 36 \\
SnapKV (last 32) & 455 & 203 & 532 & 224 & 631 & 275 & 637 & 276 \\
SnapKV (full memory) & 437 & 160 & 596 & 259 & 618 & 286 & \textbf{677} & \textbf{303} \\
CarryKV & \textbf{585} & \textbf{216} & \textbf{635} & \textbf{262} & \textbf{706} & \textbf{318} & 668 & 289 \\
\addlinespace
\multicolumn{9}{@{}l}{\emph{Query-aware capture, same question} (800 changed answers, 400 dual events)} \\
SnapKV & \textbf{725} & \textbf{343} & \textbf{758} & \textbf{363} & \textbf{785} & \textbf{390} & \textbf{789} & \textbf{391} \\
CarryKV & 655 & 272 & 710 & 321 & 757 & 360 & 719 & 325 \\
\addlinespace
\multicolumn{9}{@{}l}{\emph{Query-aware capture, other questions} (2,400 changed answers, 1,200 dual events)} \\
SnapKV & 439 & 162 & 396 & 135 & 945 & 428 & 783 & 345 \\
CarryKV & \textbf{1700} & \textbf{618} & \textbf{1949} & \textbf{819} & \textbf{2150} & \textbf{992} & \textbf{1929} & \textbf{795} \\
\midrule
\multicolumn{9}{@{}l}{\textbf{B. NatRel} (120 shared pairs per model, mean percentages across 13 models)} \\
\addlinespace[2pt]
 & \multicolumn{2}{c}{\textbf{Independent}} & \multicolumn{2}{c}{\textbf{Matched}}
 & \multicolumn{2}{c}{\textbf{Other}} & \multicolumn{2}{c}{\textbf{First-question reuse}} \\
\cmidrule(lr){2-3}\cmidrule(lr){4-5}\cmidrule(lr){6-7}\cmidrule(l){8-9}
\textbf{Method} & Changed & Dual & Changed & Dual & Changed & Dual & Changed & Dual \\
\midrule
SnapKV & 44.0 & 34.6 & \textbf{96.8} & \textbf{95.4} & 24.4 & 19.2 & 32.0 & 26.0 \\
CarryKV & \textbf{87.4} & \textbf{80.3} & 95.6 & 92.3 & \textbf{87.9} & \textbf{81.4} & \textbf{87.7} & \textbf{81.7} \\
\bottomrule
\end{tabular*}
\caption{Head-wise retention and reuse at equal KV budgets. Bold marks the highest score per condition.
Dashes indicate unevaluated settings. In panel B, independent SnapKV observes the last 32 memory tokens.
For query-aware capture, both methods see the same question.}
\label{tab:reuse-detail}
\end{table*}

On Qwen3-4B, CarryKV recovers both assignments for
216/400 swapped entities, compared with 11 for H2O,
21 for standard SnapKV, and 203 for last-32 SnapKV
(Table~\ref{tab:reuse-detail}, panel A). Relative to last-32
SnapKV, CarryKV gains 16.25 percentage points in changed
accuracy (95\% CI $[9.12,23.38]$) and 3.25 points in dual
recovery (95\% CI $[-5.25,12.00]$).
On Llama-3.1-8B, paired 95\% intervals for the differences
between CarryKV and last-32 SnapKV include zero on both
metrics. Full-memory SnapKV leads among query-independent
methods on this model.

Query-aware SnapKV selects positions using attention
from $Q_i$ after the history. CarryKV places $Q_i$ before
the history and keeps the memory tokens fixed. Each answer
uses an independent restart. Across all four models,
SnapKV leads on the capture question and CarryKV leads
on other questions, as in the NatRel means (panel B).

Matched evaluation uses $i=j$ and other-question evaluation
uses each ordered pair $i\ne j$. First-question reuse
restricts the latter to $i=1$ and $j\in\{2,3,4\}$.
On NatRel, only changed targets contribute to dual recovery,
yielding 240, 720, and 120 events per model, respectively.
All comparisons keep observations from the same source pair
together for resampling. For the effect of supplying a
question to CarryKV, the Holm family spans 13 models,
two metrics, and two conditions (matched and other).

\subsection{Model-Generated Memory and Derived Inventories}
\label{app:ckv-generated}

\subsubsection{Original-History Utility}

Natural Summary and Source-Aware Constrained Writer are each evaluated
on 200 source histories. Within each writer, Fresh Text and CarryKV
use the same generated memory for four original-history questions.
Table~\ref{tab:app-ckv-writers} separates this utility endpoint from
counterfactual recapture of the same memory.

\begin{table*}[t]
    \centering
    \small
    \setlength{\tabcolsep}{5pt}
    \begin{tabular}{@{}lrrrrrr@{}}
        \toprule
        & \multicolumn{5}{c}{\textbf{Original-history utility}}
        & \textbf{Counterfactual} \\
        \cmidrule(lr){2-6}\cmidrule(l){7-7}
        \textbf{Writer} & \textbf{Fresh Text} & \textbf{CarryKV} &
        \textbf{Gains} & \textbf{Losses} &
        \textbf{Difference (pp)} & \textbf{Dual} \\
        \midrule
        Natural Summary
        & 629/800 & 687/800 & 83 & 25 & +7.25 & 113/400 \\
        Source-Aware Constrained Writer
        & 229/800 & 427/800 & 233 & 35 & +24.75 & 109/400 \\
        \bottomrule
    \end{tabular}
    \caption{
        Generated-memory utility and separate counterfactual
        recapture. Gains and losses compare CarryKV with Fresh Text
        on original-history answers. Counterfactual dual uses
        the same generated tokens under both histories.
    }
    \label{tab:app-ckv-writers}
\end{table*}

The Natural Summary improvement has a 95\% source-cluster interval
of [4.63,9.88] percentage points. A native Compact Mapping Text
reference scores 671/800 on this evaluation; CarryKV's paired
advantage is 2.00 points (95\% CI [-2.13,6.00]). This richer-text
reference is distinct from the same-summary comparison.

\subsubsection{Visible Information and Counterfactual Readout}
\label{app:ckv-generated-readout}

Post-hoc, answer-blind syntax rules characterize the visible evidence
before attaching reader outcomes. Table~\ref{tab:app-ckv-exposure}
retains all 800 Natural Summary questions. Partial, conflicting,
and unresolved cases are not relabeled as certified binding omissions.

\begin{table}[t]
    \centering
    \small
    \setlength{\tabcolsep}{3pt}
    \begin{tabular}{@{}lrrrr@{}}
        \toprule
        \textbf{Exposure} & \textbf{Count} & \textbf{Text} &
        \textbf{CarryKV} & \textbf{Gain (pp)} \\
        \midrule
        Explicit aligned & 633 & 584 & 615 & +4.90 \\
        \shortstack[l]{Partial / conflicting /\\unresolved}
        & 142 & 45 & 72 & +19.01 \\
        Target value absent & 25 & 0 & 0 & 0.00 \\
        \midrule
        All & 800 & 629 & 687 & +7.25 \\
        \bottomrule
    \end{tabular}
    \caption{
        Rule-based Natural Summary exposure analysis.
        Text and CarryKV report correct answers within each category;
        these are not human semantic omission judgments.
    }
    \label{tab:app-ckv-exposure}
\end{table}

We recapture the original memory by teacher-forcing its tokens
after the alternative history. The constrained writer yields
109/400 dual recoveries overall. For 69 sources, the entire
inventory passed the format and source-validity checks and
the relevant role lists contained both swapped entities and
both possible values. CarryKV recovers 93/138 dual events
on this subset.

In 317 Natural Summary cases, an explicit original-history binding
conflicts with the alternative history. Fresh Text follows the
visible value in 295/317 and the alternative-history answer in
3/317; CarryKV does so in 208/317 and 93/317, respectively.
This measures text--state interaction under counterfactual recapture,
not recovery of a binding absent from the visible memory.

\subsubsection{Semantic Audit of Generated Summaries}
\label{app:ckv-audit}
For Natural Summary and NatRel, \texttt{gpt-6.1-terra}
and \texttt{gpt-6-luna} independently chose one of seven
labels per question. Each judge saw the summary, its stopping
reason, the queried entity, the relation, and the gold value.
We withheld the source history and the reader's answer.
On disagreements, \texttt{gpt-6.2-sol} assigned the final
label without seeing either vote. We requested JSON responses
with low reasoning effort and a limit of 3,000 completion
tokens per judgment, leaving temperature, top-$p$, and seed
unspecified.

We audited all 800 Natural Summary questions regardless of
their syntax labels in Table~\ref{tab:app-ckv-exposure}.
Both judges passed all 24 hidden controls and agreed on
788 of 800 questions (Cohen's $\kappa=0.952$).
In a separate check, two Claude Sonnet instances independently
classified the 142 questions left unresolved by the syntax
rules. Their consensus labels corroborated the improvement
over Fresh Text.

The audit records are dated November 25 and 27, 2026 (KST).
The dataset's \href{\CarryKVDataURL/tree/main/audit}{\texttt{audit/}}
directory provides both sets of instructions and controls,
the recorded model identifiers and request settings, and
the Natural Summary labels. NatRel labels accompany the
predictions in \texttt{records/summary/}.

We counted a binding as unstated only when the gold value
appeared in the summary and a reader could not link it to
the queried entity through an explicit statement, list order,
adjacency, or elimination. For NatRel, each of 12 models
summarized the 120 original histories before seeing any
questions. The judges agreed on 5,394 of 5,760 instances
before adjudication. Eleven models contributed the
215 qualifying cases. On the same summaries, CarryKV
answered 154 correctly and Fresh Text answered 78.
Table~\ref{tab:summary-audit} pools these cases, weighting
each question equally. Appendix~\ref{app:natrel-breakdown}
gives the counts by model.

\begin{table}[t]
\centering\small
\begin{tabular*}{\columnwidth}{@{\extracolsep{\fill}}lr@{}}
\toprule
\textbf{Method} & \textbf{Accuracy (\%)}\\
\midrule
Fresh Text & 36.3 \\
Sink + Recent & 11.6 \\
SnapKV (standard) & 7.9 \\
SnapKV (last 32 summary tokens) & 33.5 \\
SnapKV (full summary) & 69.3 \\
\textbf{CarryKV} & \textbf{71.6} \\
\bottomrule
\end{tabular*}
\caption{NatRel questions with a visible value and an
unstated binding. Each row pools the same 215 instances.
The observation window determines which source positions
SnapKV retains.}
\label{tab:summary-audit}
\end{table}

We also evaluated a writer that explicitly records
entity--relation--value triples. When the writer reliably
serializes a binding, the text itself supports retrieval.
The free-form summary analysis asks what remains accessible
when the writer leaves that association unstated.

\subsubsection{Generated-Memory-Derived Inventories}
\label{app:ckv-generated-derived}

We use the same 200 pairs as the Role-Grouped Global
Inventory evaluation, disjoint from the original-history
utility cohort. From each Source-Aware Constrained Writer
output, we extract complete literals in a public vocabulary.
We sort entities and values independently within each role
and keep roles with at least two entities and two values.

The transformation has no access to source histories,
questions, or gold answers. We log warnings and discarded
text. All 200 inventories were nonempty and fit within
128 tokens. We capture each transformed sequence under
both histories and score every pair regardless of target
coverage or answer correctness.

\begin{table}[t]
    \centering
    \small
    \setlength{\tabcolsep}{4pt}
    \begin{tabular}{@{}lrrr@{}}
        \toprule
        \textbf{Method} & \textbf{Changed} &
        \textbf{Dual} & \textbf{Unchanged} \\
        \midrule
        Fresh Text & 204 & 0 & 202 \\
        Cached Text & 204 & 0 & 202 \\
        \textbf{CarryKV}
        & \textbf{376} & \textbf{96} & \textbf{402} \\
        \bottomrule
    \end{tabular}
    \caption{
        Generated-memory-derived inventories on all 200 pairs.
        Changed and unchanged counts are out of 800;
        dual recovery is out of 400.
    }
    \label{tab:generated-derived-detail}
\end{table}

In Table~\ref{tab:generated-derived-detail}, CarryKV achieves
47.0\% changed accuracy (95\% CI [43.00,51.125]),
24.0\% dual recovery (95\% CI [19.25,29.00]), and 50.25\%
unchanged accuracy. Directionality is 30.875 points
(95\% CI [26.25,35.75]). The separate prespecified secondary family
for dual recovery against Fresh Text and directionality yields
Holm-adjusted $p<0.001$ for both tests, with intervals resampling
complete source pairs. These results extend relational following
to inventories whose contents are limited by the constrained
writer's outputs rather than complete source-fact coverage.

\subsection{Memory Storage and Runtime Scope}
\label{app:ckv-cost}

\subsubsection{Stored and Live Memory}

Across the 200 role-grouped pairs, median memory length
is 46 tokens for Qwen and 42 for Llama, well below the
128-token cap (Table~\ref{tab:app-ckv-cost}).

\begin{table}[t]
    \centering
    \footnotesize
    \setlength{\tabcolsep}{3pt}
    \begin{tabular}{@{}lrrrr@{}}
        \toprule
        \textbf{Model} & \textbf{\shortstack{Memory\\tokens}} &
        \textbf{\shortstack{Text\\bytes}} &
        \textbf{\shortstack{KV\\MiB}} &
        \textbf{\shortstack{Saved\\MiB}} \\
        \midrule
        Qwen3-4B & 46 & 101 & 6.47 & 6.49 \\
        Qwen3-8B & 46 & 101 & 6.47 & 6.49 \\
        Llama-3.1-8B & 42 & 101 & 5.25 & 5.27 \\
        \bottomrule
    \end{tabular}
    \caption{
        Median representation sizes. MiB denotes $2^{20}$ bytes.
        Logical KV and saved files contain memory positions only;
        saved sizes additionally include serialization metadata.
    }
    \label{tab:app-ckv-cost}
\end{table}

\begin{table}[t]
    \centering
    \footnotesize
    \setlength{\tabcolsep}{4pt}
    \begin{tabular}{@{}lrrr@{}}
        \toprule
        \textbf{Model} & \textbf{Text} &
        \textbf{Cached Text} & \textbf{CarryKV} \\
        \midrule
        \multicolumn{4}{@{}l}{
            \textit{Resident restart (ms / four questions)}
        } \\
        Qwen3-4B & 527.96 & 528.90 & 506.80 \\
        Qwen3-8B & 665.11 & 665.63 & 556.19 \\
        Llama-3.1-8B & 368.05 & 368.28 & 360.02 \\
        \midrule
        \multicolumn{4}{@{}l}{
            \textit{Persistence-inclusive (s / four questions)}
        } \\
        Qwen3-4B & 0.7889 & 0.6406 & 2.4813 \\
        Qwen3-8B & 0.9147 & 0.7725 & 2.5832 \\
        Llama-3.1-8B & 0.6113 & 0.4819 & 1.9434 \\
        \bottomrule
    \end{tabular}
    \caption{
        Mean wall-clock time per four-query restart.
        Each protocol averages three repeats over both histories
        of 16 fixed source pairs per model.
    }
    \label{tab:app-ckv-runtime}
\end{table}

\begin{table*}[t]
\centering
\small
\setlength{\tabcolsep}{3pt}
\begin{tabular*}{\textwidth}{@{\extracolsep{\fill}}lrrrrrrrr@{}}
\toprule
& \multicolumn{6}{c}{\textbf{Query-independent capture}}
& \multicolumn{2}{c}{\textbf{Other questions}} \\
\cmidrule(lr){2-7}\cmidrule(l){8-9}
& \multicolumn{3}{c}{Changed answers (/480)}
& \multicolumn{3}{c}{Dual recovery (/240)}
& \multicolumn{2}{c}{Dual recovery (/720)} \\
\cmidrule(lr){2-4}\cmidrule(lr){5-7}\cmidrule(l){8-9}
\textbf{Model} & Last 32 & Full & CarryKV
& Last 32 & Full & CarryKV & SnapKV & CarryKV \\
\midrule
Qwen2.5-3B & 150 & 139 & \textbf{352} & 48 & 42 & \textbf{147} & 68 & \textbf{430} \\
Qwen2.5-7B & 178 & 194 & \textbf{368} & 59 & 68 & \textbf{146} & 73 & \textbf{455} \\
Qwen2.5-14B & 155 & 250 & \textbf{442} & 67 & 103 & \textbf{207} & 133 & \textbf{649} \\
\addlinespace[2pt]
Qwen3-4B & 163 & 198 & \textbf{404} & 58 & 75 & \textbf{179} & 142 & \textbf{579} \\
Qwen3-8B & 147 & 204 & \textbf{441} & 58 & 82 & \textbf{207} & 134 & \textbf{622} \\
Qwen3-14B & 217 & 222 & \textbf{451} & 82 & 91 & \textbf{214} & 159 & \textbf{686} \\
\addlinespace[2pt]
Llama-3.2-3B & 226 & 264 & \textbf{330} & 92 & 110 & \textbf{139} & 144 & \textbf{401} \\
Llama-3.1-8B & 305 & 322 & \textbf{457} & 128 & 135 & \textbf{221} & 241 & \textbf{669} \\
\addlinespace[2pt]
Gemma-2-9B & 262 & 249 & \textbf{475} & 114 & 105 & \textbf{236} & 177 & \textbf{702} \\
Gemma-3-12B & 347 & 325 & \textbf{477} & 153 & 136 & \textbf{237} & 209 & \textbf{715} \\
\addlinespace[2pt]
Mistral-7B & 245 & 353 & \textbf{407} & 100 & 159 & \textbf{182} & 177 & \textbf{559} \\
EXAONE-3.5-7.8B & 168 & 194 & \textbf{416} & 61 & 71 & \textbf{188} & 122 & \textbf{555} \\
gpt-oss-20b & 181 & 207 & \textbf{431} & 59 & 69 & \textbf{201} & 17 & \textbf{599} \\
\midrule
Qwen3-32B & -- & -- & 465 & -- & -- & 226 & -- & -- \\
\bottomrule
\end{tabular*}
\caption{NatRel recovery by model on 120 shared pairs.
Last 32 and Full refer to head-wise SnapKV observing the last 32 memory tokens
or the entire memory, respectively. The final two columns compare caches
built for one question and reused for a different question. Bold marks
the best result in each comparison. Qwen3-32B was evaluated
separately and is excluded from the means over 13 models.}
\label{tab:natrel-by-model}
\end{table*}

The fresh scaffold adds a median of 59 tokens for Qwen and
80 for Llama, bringing live restart KV to approximately
14.77 and 15.25\,MiB, respectively. The 101-byte text size
refers to the controlled inventory.

\noindent\textbf{Quantized retention.}
For Qwen3-4B, quantizing each retained key and value vector
to 8 bits with a per-vector scale and dequantizing at restart
reduces estimated memory-only storage from 6.47 to
approximately 3.3\,MiB. On the same 200 pairs, changed-answer
accuracy was 585/800 in BF16 and 589/800 with 8-bit storage.
Dual recovery was 216/400 and 219/400, respectively.

\subsubsection{Separately Measured Execution Boundaries}

Each timing run used a single NVIDIA RTX A6000 (48\,GB).
Resident timing covers restart preparation and four
independent query continuations after memory production
(Table~\ref{tab:app-ckv-runtime}). Persistence-inclusive
timing also covers method-specific preparation or capture
and a storage round-trip on a local filesystem with a warm
page cache. The difference includes both preparation and I/O.

For 16 Natural Summary sources, actual generation followed by
resident restart and four answers takes 4.4295 seconds for Fresh
Text and 4.3649 for CarryKV. The separate persistence-inclusive
protocol yields 4.7645 and 4.5541 seconds. The 42/64 Text and 52/64
CarryKV answers reproduce archived outputs and are not new
independent accuracy samples.

Both protocols exclude model loading, cold-process
recovery, and network transfer.

\newpage
\subsection{NatRel Results by Model}
\label{app:natrel-breakdown}

\noindent\textbf{Recovery across questions.}
Table~\ref{tab:natrel-by-model} shows that CarryKV
leads both memory-conditioned SnapKV variants on the same
120 pairs for all 13 models in the comparison. When the question
changes, its dual recovery exceeds query-aware SnapKV by
35.7--80.8 percentage points. Even at the smallest gap,
on Llama-3.2-3B, CarryKV recovers 401 of 720 dual events,
compared with 144 for SnapKV.

\noindent\textbf{Recovery from generated summaries.}
When each model writes its own summary, the number
of questions with an unstated binding ranges from 0 to 38
(Table~\ref{tab:natrel-summary-models}). CarryKV improves
on Fresh Text for all 11 models with eligible cases.
On Llama-3.2-3B, which contributes the most cases,
CarryKV answers 22 of 38 correctly, up from 13 with
Fresh Text.

\newpage
\begin{table}[ht]
\centering
\small
\setlength{\tabcolsep}{2pt}
\begin{tabular*}{\columnwidth}{@{\extracolsep{\fill}}lrrr@{}}
\toprule
\textbf{Model} & \textbf{Cases} & \textbf{Fresh Text} & \textbf{CarryKV} \\
\midrule
Qwen2.5-3B & 0 & -- & -- \\
Qwen2.5-7B & 15 & 7 & 9 \\
Qwen2.5-14B & 12 & 2 & 6 \\
Qwen3-4B & 26 & 6 & 19 \\
Qwen3-8B & 4 & 3 & 4 \\
Qwen3-14B & 22 & 12 & 20 \\
Llama-3.2-3B & 38 & 13 & 22 \\
Llama-3.1-8B & 20 & 7 & 17 \\
Gemma-2-9B & 19 & 11 & 18 \\
Gemma-3-12B & 15 & 6 & 15 \\
Mistral-7B & 33 & 8 & 17 \\
EXAONE-3.5-7.8B & 11 & 3 & 7 \\
\midrule
\textbf{Total} & \textbf{215} & \textbf{78} & \textbf{154} \\
\bottomrule
\end{tabular*}
\caption{NatRel summary audit. For each model,
we count how many of 480 questions have a visible
answer value but an unstated binding. The last two
columns give correct answers on those cases.}
\label{tab:natrel-summary-models}
\end{table}

\end{document}